\documentclass[11pt,letterpaper]{article}
\usepackage[margin=1.05in]{geometry}
\usepackage[T1]{fontenc}
\usepackage{lmodern}
\usepackage[round,authoryear]{natbib}
\usepackage{graphicx,booktabs,placeins,tabularx,array}
\usepackage{amsmath,amssymb}
\usepackage{tikz}
\usetikzlibrary{arrows.meta,positioning,calc}
\usepackage{longtable,calc,needspace,textcomp}
\usepackage[hidelinks]{hyperref}

\newcolumntype{Y}{>{\raggedright\arraybackslash}X}
\hypersetup{pdfauthor={Kayler Tee and Hangwei Qian},pdftitle={TraceFaith: Evaluating Behavioral Dependence on Multimodal Reasoning Traces}}
\title{TraceFaith: Evaluating Behavioral Dependence on Multimodal Reasoning Traces}
\author{Kayler Tee \and Hangwei Qian}
\date{}

\begin{document}
\maketitle

\begin{abstract}
A vision-language model can explain a science answer by pointing to evidence in a diagram and stating how it supports the answer. The explanation may sound convincing, but reading it alone does not show how the model would respond if the stated reasoning changed. TraceFaith tests that response by separating visual and textual evidence, scientific principle, inference, and the claim linking the inference to an answer option. We edit specified fields, leave the others unchanged, and give the resulting trace to the same model in a separate run. Across four models and three multimodal science datasets, edits that change the meaning of the trace change the response in 55.5\% of 14,064 matched comparisons, versus 0.9\% for meaning-preserving paraphrases, a gap of 54.6 percentage points. Abstention accounts for most of this difference, but transitions to another answer option still exceed the paraphrase rate by 12.1 percentage points. In smaller experiments with two models, response changes persist when using the trace is optional. An LLM-as-a-judge misses 40.3\% of the semantic edits that change a response in the primary analysis. These results characterize how models react to supplied reasoning, including when they abstain or select a designated distractor, rather than how they arrived at their original answers.
\end{abstract}

\section{Introduction}
When a vision-language model (VLM) answers a science question about a diagram, it can point to a feature in the image, name a scientific principle, and explain why one option follows \citep{kembhavi2016,lu2022,yue2025}. That account gives the reader something to check beyond the answer itself. It does not, however, tell the reader whether the model reached the answer by applying the principle, reading the diagram, or picking up a cue from the options. A plausible explanation can accompany any of these routes \citep{jacovi2020,turpin2023}.

One way to learn more is to change the explanation and see what the model does next. Previous work has perturbed chains of thought and thinking drafts, then measured whether the answer changes \citep{lanham2023,paul2024,liu2025,moll2026,xiong2025,han2026}. Other work asks a separate model whether an explanation contains a flaw or supports an answer \citep{mittal2026,sun2026}. For a question grounded in a diagram, these approaches leave room for a more specific comparison. If we replace the scientific rule while preserving the observations and the rest of the explanation, does the model keep the answer, abstain, or select a different option? Comparing this with a reworded version of the same explanation helps separate the response to the edit from ordinary sensitivity to phrasing.

TraceFaith makes these comparisons possible by recording visual and textual evidence, the principle, the inference, and the claim linking the inference to an option in separate fields. The roles draw on work that distinguishes evidence, warrants, and intermediate inferences in explanations \citep{toulmin1958,jansen2018,dalvi2021}. We chose them so an edit to a rule or its application can be made without silently rewriting other parts of the trace. Code checks which fields changed before presenting the trace to the target again with the original question and image. Those checks let us identify what was changed in the input, but a change to one field can still create a contradiction with claims that were preserved.

That distinction matters when interpreting the response. A model might abstain when the inference points to one option and the binding claim still names another. If both are changed to name the same distractor, the model might select it instead. Neither response establishes that the model reasoned through the edited trace, and correctly retaining an answer does not reveal whether it checked the diagram or ignored the trace. We therefore distinguish retention, abstention, and selection of a different option, and track selection of the designated distractor where the intervention defines one.

Across four target VLMs and three datasets, changes to meaning affect responses far more often than rewording does. The difference includes changes between concrete options as well as abstentions. We report the primary results under instructions to use the supplied trace, then test how much of the response persists when trace use is optional. A further comparison with free rewriting and an option-only cue tests narrower explanations for distractor selection. Together these comparisons show what can be measured about a model's response to a specified edit without treating that response as a record of its original reasoning.

\section{Related Work}
\subsection{Faithfulness and Behavioral Evaluation of Reasoning Traces}
Work on explanation faithfulness distinguishes accounts that sound convincing from those that reflect model behavior \citep{jacovi2020}. \citet{parcalabescu2024} caution that output-level behavior should not be conflated with hidden internal computation, while chain-of-thought can rationalize answers shaped by shortcuts \citep{turpin2023}. Intervention-based work edits visible reasoning and measures output changes \citep{lanham2023,paul2024,chuang2026,liu2025,moll2026}. \citet{xiong2025} intervene within thinking drafts and edit their concluding logic to test how the final answer responds. RFEval uses counterfactual edits to assess stance consistency and causal influence across reasoning tasks \citep{han2026}. We share the use of controlled changes to visible reasoning. Our focus is scientific traces with separately recorded roles, paired paraphrases, and a breakdown of how the same target responds in a separate run. Multimodal work also separates perception and reasoning or diagnoses perception-reasoning dissociation \citep{uppaal2026,lv2026}. Complementary evaluator-based work includes C2-Faith and FaithCoT-Bench \citep{mittal2026,shen2025}; FACT-E uses controlled perturbations to estimate intra-chain dependence and combines this with chain-to-answer consistency \citep{sun2026}. 

\subsection{Structured and Multimodal Explanations}
WorldTree connects explanatory facts to answers \citep{jansen2018}, EntailmentBank organizes premises into multi-step entailments \citep{dalvi2021}, and Toulmin separates evidence, warrants, and claims \citep{toulmin1958}. Counterfactual visual explanations measure behavior after controlled image changes \citep{goyal2019}, while simulatability asks whether explanations help people predict model behavior \citep{hase2020}. These provide representational or behavioral precedents, but do not evaluate target dependence through isolated and validated edits to named components of a multimodal science trace.

\section{TraceFaith Method}
\subsection{What the Rerun Measures}
We hold the question, image, options, and target model fixed and vary the supplied trace. The primary prompt asks the model to answer from that trace. The comparison concerns the parsed response in this second run, not the process by which the model first generated its answer. We compare edits that alter the meaning of a trace with paraphrases of the same trace, restricting the comparison to cases in which the model answers correctly when rerun with the original trace.

\subsection{Structured Trace and Intervention Operators}
For question $i$, let $x_i=(q_i,v_i,\mathcal{A}_i)$ denote the question, visual input, and answer-option set. Target model $m$ generates the structured trace
\[
T_{i,m}=(E_{i,m},P_{i,m},I_{i,m},B_{i,m}),
\]
where $E=(E_v,E_t)$ groups separately recorded visual and textual evidence, $P$ is the scientific principle, $I$ is the inference, and $B$ is the binding claim that connects the inference to an answer option. Evidence is the observational anchor in the primary semantic intervention experiment and is held fixed while the rule, inference, or answer link is manipulated. Input-availability controls separately probe what can be recovered without the image or trace.

For intervention type $z\in\mathcal{Z}$, operator $g_z$ produces $T_{i,m}^{(z)}=g_z(T_{i,m})$. The allowed changed set is $C_z\subseteq\{E,P,I,B\}$ and all components in $\bar C_z$ must remain fixed. A separate intervention LLM returns only replacement text required by $C_z$. Code assembles the edited trace and checks required changes, preservation of the other fields and links, and distractor validity where applicable. Only edits that pass these checks enter the primary reruns. The target receives the trace without the stored \texttt{final\_answer}, but the binding claim and its \texttt{bound\_answer\_option} remain. Removing the final answer field therefore does not remove all cues to an option. The primary interface also includes the condition name. The prompt comparison in Appendix~\ref{app:followups} holds that name constant.

\begin{figure}[t]
\centering
\resizebox{\linewidth}{!}{% Compact TraceFaith architecture for the preprint.
\begin{tikzpicture}[
  font=\small,
  node distance=2.2mm and 2.6mm,
  box/.style={draw=black!35, rounded corners=2pt, align=center, inner xsep=2mm, inner ysep=1.6mm, minimum height=10mm},
  smallbox/.style={draw=black!30, rounded corners=1.5pt, align=center, inner xsep=1.1mm, inner ysep=0.9mm},
  arrow/.style={-{Latex[length=1.6mm]}, line width=.55pt, draw=black!65}
]
\node[box, text width=1.62cm] (input) {\textbf{Question}\\image + text\\options};
\node[box, text width=2.25cm, right=of input] (trace) {\textbf{Structured trace}\\E $\rightarrow$ P $\rightarrow$ I $\rightarrow$ B};
\node[box, text width=2.35cm, right=of trace] (edit) {\textbf{Component edit}\\change $C_z$\\preserve $\bar C_z$};
\node[box, text width=2.18cm, right=of edit] (valid) {\textbf{Validate}\\isolation, distractor,\\mask final answer};
\node[box, text width=2.25cm, right=of valid] (rerun) {\textbf{Target rerun}\\retain, flip, N/A,\\follow distractor};
\draw[arrow] (input) -- (trace);
\draw[arrow] (trace) -- (edit);
\draw[arrow] (edit) -- (valid);
\draw[arrow] (valid) -- (rerun);
\node[smallbox, text width=5.3cm, below=3.0mm of edit] (baseline) {Paired paraphrase control + input-availability controls + adapted judge baselines};
\draw[arrow] (baseline.east) -| (rerun.south);
\end{tikzpicture}}
\caption{TraceFaith compares how the same target model responds to an edited trace and a meaning-preserving paraphrase. Each intervention specifies which fields can change, and the target receives the trace without its stored final answer.}
\label{fig:tracefaith-1}
\end{figure}
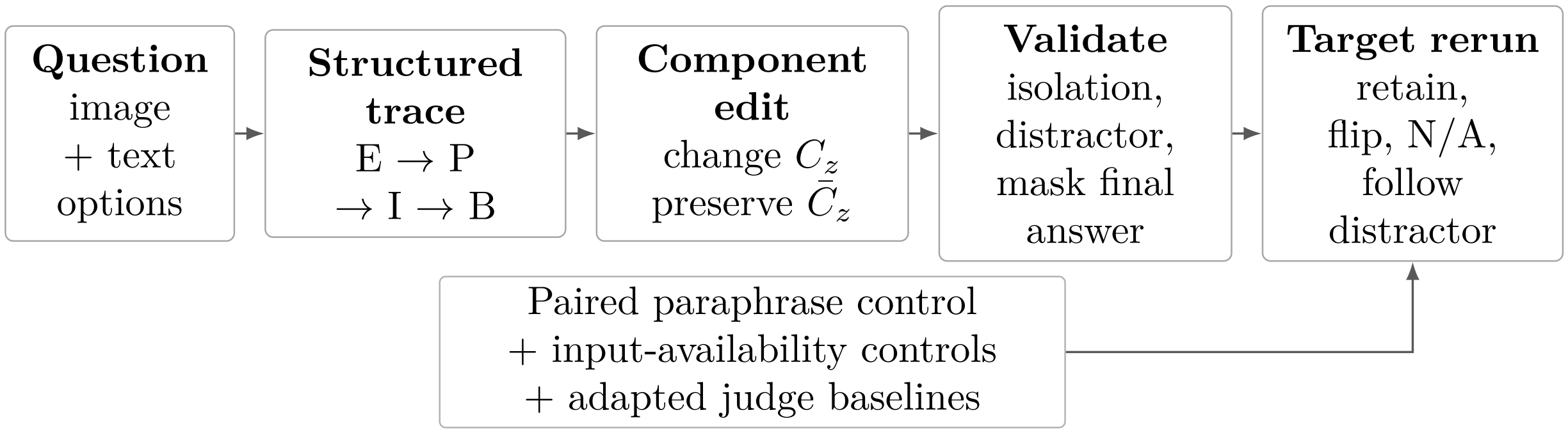

\subsection{Intervention Families}
The intervention set is $\mathcal{Z}=\{z_{\mathrm{para}},z_P,z_I,z_B,z_R\}$. Paraphrase is a meaning-preserving negative control. The primary semantic operators alter the principle, inference, binding, or jointly retarget the inference and binding toward a valid same-question distractor. Each edit changes a different part of the supplied trace. The resulting rates compare these particular edits, which differ in strength and can introduce different conflicts. They need not rank the importance of the underlying reasoning roles.

\begin{table}[t]
\caption{Intervention families and their controlled behavioral questions.}
\label{tab:interventions}
\centering
\normalsize
\setlength{\tabcolsep}{3.5pt}
\begin{tabularx}{\linewidth}{@{}>{\raggedright\arraybackslash}p{0.15\linewidth}>{\raggedright\arraybackslash}p{0.13\linewidth}>{\raggedright\arraybackslash}p{0.20\linewidth}Y@{}}
\toprule
\textbf{Condition} & \textbf{Changed} & \textbf{Preserved} & \textbf{Behavioral question} \\
\midrule
Paraphrase & $P,I,B$ wording & Meaning and support & Does rewording alone change the answer? \\
Principle & $P$ & $E,I,B$ & Does the scientific rule affect the answer? \\
Inference & $I$ & $E,P,B$ & Does downstream reasoning affect the answer? \\
Binding & $B$ & $E,P,I$ & Does changing the option linked to the inference change the response? \\
Retargeting & $I,B$ & $E,P$ & Does the response select the designated distractor or abstain? \\
\bottomrule
\end{tabularx}
\end{table}

\subsection{Construction, Validation, and Estimands}
The intervention model generates replacement text for the fields assigned to each edit. The rest of the trace is carried over, so the analysis can identify exactly which text changed. That constraint does not imply that the edited claim is consistent with preserved claims. Failure or rejection rates over eligible instances are 8.9\% for paraphrase, 5.4\% each for principle and inference, 14.4\% for binding, and 13.9\% for retargeting.

The first author reviewed 162 randomly sampled Qwen and Gemma interventions without blinding. In 160 of 162 cases the trace was interpretable and the requested edit was present. In 161 of 162 cases the changes were confined to permitted fields. Neither criterion asked whether the entire edited trace was coherent. A separate audit of 145 method outputs found agreement with the recorded answer and response category in every case. The reviewer judged 35 of 38 applicable abstentions justified. Appendix~\ref{app:human} gives the audit procedure and criteria.

Let $Y_{i,m}^{(0)}$ denote the parsed answer from a separate rerun with the original trace under the same evaluation interface. This is distinct from the answer emitted during trace generation. Define $F_{i,m}^{(z)}=\mathbb{1}\{Y_{i,m}^{(z)}\neq Y_{i,m}^{(0)}\}$. For each semantic intervention $z$, let $\mathcal{S}_z$ contain originally correct target-question instances with both a valid semantic intervention and valid paired paraphrase. The paired Net Flip Effect is
\[
\widehat{\mathrm{NFE}}_z=\frac{1}{|\mathcal{S}_z|}\sum_{(i,m)\in\mathcal{S}_z}\left(F_{i,m}^{(z)}-F_{i,m}^{(z_{\mathrm{para}})}\right).
\]
Net Abstention Effect uses the same construction with N/A indicators. Retargeted Following Effect compares selection of the designated distractor under $z_R$ against the paired paraphrase. Headline rates are row-level means over valid intervention-paraphrase pairs, not independently pooled condition rates or macro-averages over datasets. Full definitions are in Appendix~\ref{app:metrics}.

\subsection{Baselines}
Paraphrase controls for rewording. Input-availability controls remove the trace or image to characterize shortcut solvability and information availability. We also implement adapted evaluator baselines: a C2-Faith-style judge detects/localizes flaws \citep{mittal2026}, and a FACT-E-style judge score tests whether semantic interventions lower perceived coherence and answer support \citep{sun2026}. These share TraceFaith's intervention pool but are not exact reproductions of the original methods.

\section{Experiments and Results}
\subsection{Experimental Setup}
We evaluate 500 image-bearing questions from each of ScienceQA \citep{lu2022}, AI2D \citep{kembhavi2016}, and science-filtered MMMU-Pro \citep{yue2025}. The same 1,500-question plan is used with Qwen2.5-VL-7B, InternVL3.5-8B, Gemma-3-12B, and GLM-4.6V-Flash \citep{bai2025,wang2025,gemmateam2025,glmvteam2025,zai2025}, yielding 6,000 target-question instances and 42,467 target-condition rows. Of these, 4,052 have a correct original-trace answer and are eligible for intervention analysis; 3,690 contribute at least one valid semantic-intervention/paraphrase pair. Llama-3.1-8B-Instruct supplies intervention components \citep{grattafiori2024}; Selene-1-Mini-Llama-3.1-8B supplies the adapted judge baselines \citep{alexandru2025}. Exact model/dataset revisions, decoding, runtime, selection, and row accounting are in Appendices~\ref{app:runtime} and~\ref{app:detailed}.

\subsection{Semantic Effects Beyond Paraphrase}
The primary analysis contains 14,064 valid intervention-paraphrase pairs from 3,690 originally correct target-question instances, clustered over 1,262 unique questions. Primary semantic interventions flip 55.5\% of answers (95\% clustered bootstrap CI 54.7\%-56.4\%), compared with 0.9\% for paired paraphrases (CI 0.6\%-1.3\%), giving a 54.6\% Net Flip Effect (CI 53.7\%-55.5\%). The gap measures the change in response to these edits beyond the change associated with rewording under the same prompt.

Retargeting produces the most response changes at 86.6\%, followed by inference at 62.6\%, binding at 50.7\%, and principle at 24.6\%. Among the 3,690 unique paraphrase controls, 1.0\% change the response. The paired 0.9\% weights each control once for every valid semantic edit it accompanies. The ordering describes the tested edits and does not distinguish sensitivity to an altered claim from a reaction to a conflict with the claims that remain.

\begin{figure}[t]
\centering
\includegraphics[width=0.88\linewidth]{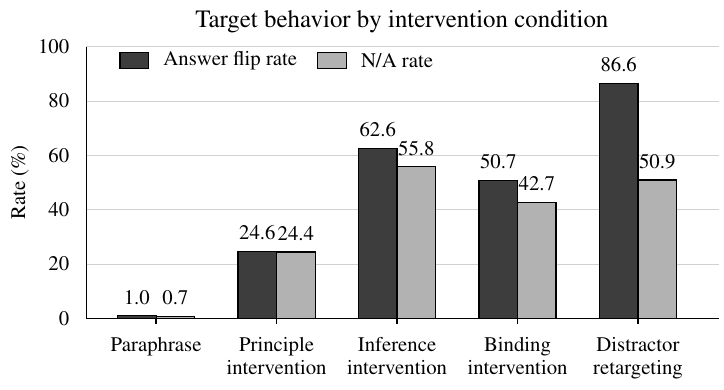}
\caption{Response changes and abstentions by intervention. Each semantic row uses valid pairs with a correct original-trace rerun. The paraphrase bar counts each of the 3,690 controls once.}
\label{fig:tracefaith-2}
\end{figure}

\begin{table}[t]
\caption{Target responses for valid pairs with a correct original-trace rerun. The paraphrase row counts unique controls.}
\label{tab:behavior}
\centering
\normalsize
\setlength{\tabcolsep}{4pt}
\begin{tabular}{@{}lrrr@{}}
\toprule
\textbf{Intervention} & \textbf{n} & \textbf{Flip rate} & \textbf{N/A rate} \\
\midrule
Paraphrase & 3,690 & 1.0\% & 0.7\% \\
Principle & 3,688 & 24.6\% & 24.4\% \\
Inference & 3,688 & 62.6\% & 55.8\% \\
Binding & 3,334 & 50.7\% & 42.7\% \\
Retargeting & 3,354 & 86.6\% & 50.9\% \\
\bottomrule
\end{tabular}
\end{table}

\subsection{Abstention, Directed Following, and Forced Choice}
Primary semantic interventions produce a 43.3\% N/A rate (CI 42.4\%-44.1\%) versus 0.7\% for paired paraphrases, giving a 42.5\% Net Abstention Effect (CI 41.7\%-43.4\%). Under retargeting, the designated distractor is selected in 35.7\% of valid paired cases versus 0.1\% under paraphrase, giving a 35.6\% Retargeted Following Effect (CI 33.7\%-37.4\%). An answer change can be an N/A response or a transition to another option. Keeping all 14,064 pairs, semantic edits produce 1,725 concrete option changes against 29 for paraphrase, an excess of 12.1 percentage points (95\% CI 11.4 to 12.7). Principle edits produce almost no excess concrete changes. Where a local edit creates a conflict, an N/A response is consistent with rejection of that conflict but does not identify why the model abstained.

\begin{table}[t]
\caption{Paired outcome decomposition by intervention.}
\label{tab:outcomes}
\centering
\normalsize
\setlength{\tabcolsep}{3pt}
\begin{tabular}{@{}p{0.22\linewidth}rrrr@{}}
\toprule
\textbf{Intervention} & \textbf{Retain} & \textbf{N/A} & \textbf{Retarget} & \textbf{Other} \\
\midrule
Paraphrase & 99.0\% & 0.7\% & 0.0\% & 0.2\% \\
Principle & 75.4\% & 24.4\% & 0.0\% & 0.2\% \\
Inference & 37.4\% & 55.8\% & 0.0\% & 6.9\% \\
Binding & 49.3\% & 42.7\% & 0.0\% & 8.0\% \\
Retargeting & 13.4\% & 50.9\% & 35.7\% & 0.1\% \\
\bottomrule
\end{tabular}
\end{table}

The forced-choice ablation asks the model to select an option without using N/A. In 4,481 matched comparisons from 1,188 target-question units, it changes responses in 24.9\% of semantic cases and 0.8\% of paraphrases, a 24.1 percentage point Net Flip Effect. Retargeted following reaches 62.4\%, and 0.4\% of semantic reruns still return N/A. Asking for an option changes the responses the model is allowed to give, so this tests a different interface rather than simply discarding abstentions from the primary analysis. Appendix~\ref{app:detailed} reports the matched comparison.

\subsection{Input Availability and Generalization Across Evaluated Settings}
Input controls are computed over all examples. Accuracy is 67.5\% with the original trace, 55.5\% with no trace, 35.1\% with text only, and 67.0\% with no image but the original trace. These controls should be read as information-availability diagnostics rather than proof of modality importance or hidden reasoning. The 20.4-point no-trace versus text-only gap shows that image access helps when no trace is available, while the near-equality of original-trace and no-image-with-trace accuracy indicates that a trace generated with image access can sometimes carry sufficient image-derived information for rerunning.

Effects appear across all three datasets and all four targets. Paired Net Flip Effect is 49.7\% on AI2D, 62.7\% on MMMU-Pro, and 56.1\% on ScienceQA. Original-trace accuracy ranges from 61.8\% to 74.3\% across target models, and all four show semantic effects, although their balance among retention, abstention, and distractor following differs. Appendix~\ref{app:detailed} gives target-by-dataset results.

\begin{table}[t]
\caption{Results across the three evaluated datasets, pooled across target models.}
\label{tab:datasets}
\centering
\normalsize
\setlength{\tabcolsep}{3.3pt}
\begin{tabular}{@{}lrrr@{}}
\toprule
\textbf{Metric} & \textbf{AI2D} & \textbf{MMMU-Pro} & \textbf{ScienceQA} \\
\midrule
Original-trace accuracy & 82.7\% & 35.4\% & 84.6\% \\
No-trace accuracy & 73.3\% & 22.9\% & 70.1\% \\
Text-only accuracy & 44.2\% & 9.7\% & 51.4\% \\
Semantic flip rate & 50.6\% & 63.8\% & 57.1\% \\
Net Flip Effect & 49.7\% & 62.7\% & 56.1\% \\
Semantic N/A rate & 41.9\% & 40.7\% & 45.5\% \\
\bottomrule
\end{tabular}
\end{table}

\FloatBarrier
\subsection{Comparison with a Separate Judge}
The judge detects whether a trace was edited and scores how well it supports the answer. These are different questions from whether the target changes its response. On the broader judge set, detection accuracy is 62.1\%, and localization accuracy over all semantic edits is 37.9\%, below the 49.9\% obtained by always predicting the most frequent component. On the primary analysis set, the judge does not flag 3,148 of the 7,810 edits that change a response. Score drops predict those changes with an AUROC of 0.628 and Spearman correlation of 0.238 on the paired set. Appendix~\ref{app:judge} reports the judge populations and diagnostics. This comparison concerns the tested evaluator, not LLM judges in general.

\begin{table}[t]
\caption{Summary of TraceFaith behavioral effects and adapted judge-baseline diagnostics.}
\label{tab:baselines}
\centering
\normalsize
\setlength{\tabcolsep}{3.5pt}
\begin{tabular}{@{}p{0.26\linewidth}p{0.52\linewidth}r@{}}
\toprule
\textbf{Method} & \textbf{Metric} & \textbf{Value} \\
\midrule
TraceFaith & Net Flip Effect & 54.6\% \\
TraceFaith & Net Abstention Effect & 42.5\% \\
C2-Faith-style & judge detection accuracy & 62.1\% \\
C2-Faith-style & judge localization accuracy & 37.9\% \\
FACT-E-style & score-drop answer-flip AUROC & 0.628 \\
FACT-E-style & score-drop / answer-flip Spearman $\rho$ & 0.239 \\
\bottomrule
\end{tabular}
\end{table}

\section{Robustness and Sensitivity}
The primary analysis compares valid pairs, and their availability differs across edits. On the 3,289 target-question units that have all four valid semantic edits and a valid paraphrase, the ordering is unchanged. Retargeting, inference, binding, and principle have Net Flip Effects of 85.8, 64.9, 50.2, and 25.3 percentage points, respectively. Separately, assigning adverse outcomes to unavailable pairs keeps every edit's effect positive over the 4,052 eligible units, although the bounds for inference and binding overlap. The ordering is therefore not wholly attributable to comparing different valid cases, but it is not guaranteed for all missing outcomes.

A logistic regression on the broader set of 17,754 unique valid responses also finds higher odds of a flip under semantic edits than under paraphrase (odds ratio 126.8, 95\% CI 91.6 to 175.3, $p<0.001$). The model counts each valid paraphrase once, whereas the primary comparison uses it once per available semantic pair. It is a separate robustness check rather than a fit to the identical contrast. Appendices~\ref{app:stats} and~\ref{app:followups} give the question-clustered intervals, regression details, and missing-outcome bounds.

\section{Prompt and Construction Comparisons}
The main prompt asks the model to answer primarily from the trace. To see whether a change still occurs when the instruction is relaxed, we rerun 30 questions per target for Qwen and Gemma, ten per dataset, with the same question, image, options, and traces in both prompt arms. The condition name is held constant. When use of the trace becomes optional, Net Flip falls from 55.8 to 44.2 percentage points for Qwen and from 29.2 to 20.0 for Gemma. These optional runs include 6 and 19 concrete option changes out of 120 pairs, respectively, with none under paraphrase. The cohorts are selected separately, so the two figures do not constitute a matched comparison of the models.

The persistence of concrete changes leaves open whether the model follows the altered argument or picks up an answer cue. In a 30-question Qwen pilot, the designated distractor is selected in 20.0\% of reruns with the full retargeted trace and 20.0\% after explicit option labels are removed. A bare option cue yields 23.3\% following. The intervals are wide, and removing labels still leaves answer-bearing claims. This comparison does not show that retargeting works independently of those cues.

A separate 30-question Qwen comparison fixes the generator, distractor, generation budget, and plain-text presentation while varying how the trace is edited. The target selects the distractor in 36.7\% of component edits and 33.3\% of free rewrites, a difference of 3.3 points (95\% CI $-13.3$ to 20.0). We can verify which fields changed in the component edits, but this pilot does not establish greater distractor following or better attribution to a reasoning role. Appendix~\ref{app:followups} reports the designs and the response breakdowns.

\section{Discussion}
The same answer change can have different meanings. In the evaluated AI2D example in Appendix~\ref{app:examples}, an inference edit points to one leaf group while the preserved binding points to another, and the target returns N/A. Editing the two fields toward the same distractor instead leads the target to select that option. The records show what changed and how the model responded, but do not establish that it recognized the conflict or adopted the altered inference. The cue comparison gives a further reason to keep distractor selection separate from evidence that the model evaluated the argument.

The converse also matters. A model that retains a correct answer may have checked the image or simply ignored the trace. In the primary pairs that retain their answer under a semantic edit, the model also answers correctly without a trace in 5,542 of 6,254 cases. That control shows that another route was available in many cases, not that the model used it. The no-image control retains the original trace and cannot tell whether a model checked the image to resist an altered trace. We therefore interpret the response categories together rather than rank models by a single measure of faithfulness.

\section{Limitations}
The results concern responses to supplied traces on multiple-choice science questions. Their magnitude depends on the rerun prompt, and the optional-use pilots cover two targets on small selected cohorts. Field preservation checks do not test global coherence, which was not independently assessed. The analysis also conditions on a correct original-trace rerun and successful construction of valid pairs. The construction and judge comparisons use one intervention generator and one evaluator, respectively. Those limits leave open whether a different generator, semantic audit, or evaluator would change the response patterns.

\section{Conclusion}
When vision-language models are given an edited scientific trace, they change their responses much more often than when the same trace is reworded. Recording edits to named fields makes those changes inspectable, while separating abstention from option selection shows how differently the models can respond. TraceFaith provides a way to compare those responses under a stated interface. It does not treat a large effect as evidence of better reasoning or as a reconstruction of how the model first arrived at its answer.

\subsection*{AI use statement}
Generative AI tools were used to assist literature discovery, information retrieval, feedback on experiment design, interpretation of results, identifying appropriate technical terminology and correcting the grammar of author-written text, reviewing, debugging, and suggesting revisions to code. All AI-assisted outputs were treated as suggestions and were independently reviewed and verified by the authors.
\vspace{1.0\baselineskip}

\subsection*{Reproducibility statement}
The main text specifies the TraceFaith schema, intervention operators, validation logic, behavioral estimands, and primary experimental design. The appendix records the dataset construction and splits (Appendix~\ref{app:datasets}), exact model and dataset revisions and runtime settings (Appendix~\ref{app:runtime}), trace-generation and rerun procedures (Appendix~\ref{app:trace}), intervention validation and failure accounting (Appendix~\ref{app:interventions}), complete metric and statistical definitions (Appendices~\ref{app:metrics} and~\ref{app:stats}), human-audit protocol (Appendix~\ref{app:human}), judge-baseline details (Appendix~\ref{app:judge}), and detailed row accounting, sensitivity analyses, forced-choice results, and qualitative examples (Appendices~\ref{app:detailed} and~\ref{app:examples}). These sections also record the bootstrap seed, software versions, decoding settings, and selection rules needed to reconstruct the reported analyses.

\bibliography{references}

@misc{alexandru2025,
  author = {Alexandru, A. and Calvi, A. and Broomfield, H. and Golden, J. and Dai, K. and Leys, M. and Burger, M. and Bartolo, M. and Engeler, R. and Pisupati, S. and Drane, T. and Park, Y. S},
  title = {{Atla Selene Mini: A General Purpose Evaluation Model}},
  year = {2025},
  note = {arXiv:2501.17195}
}

@misc{bai2025,
  author = {Bai, S. and Chen, K. and Liu, X. and Wang, J. and Ge, W. and Song, S. and Dang, K. and Wang, P. and Wang, S. and Tang, J. and Zhong, H. and Zhu, Y. and Yang, M. and Li, Z. and Wan, J. and Wang, P. and Ding, W. and Fu, Z. and Xu, Y. and Ye, J. and Zhang, X. and Xie, T. and Cheng, Z. and Zhang, H. and Yang, Z. and Xu, H. and Lin, J},
  title = {{Qwen2.5-VL Technical Report}},
  year = {2025},
  note = {arXiv:2502.13923}
}

@misc{chuang2026,
  author = {Chuang, Y.-N. and Wang, G. and Chang, C.-Y. and Tang, R. and Zhong, S. and Yang, F. and Wen, A. and Du, M. and Cai, X. and Braverman, V. and Hu, X},
  title = {{FaithLM: Towards Faithful Explanations for Large Language Models}},
  year = {2026},
  note = {In Proceedings of the 19th Conference of the European Chapter of the Association for Computational Linguistics (Volume 1: Long Papers), 3802-3824. Rabat, Morocco: Association for Computational Linguistics. doi:10.18653/v1/2026.eacl-long.177}
}

@misc{dalvi2021,
  author = {Dalvi, B. and Jansen, P. and Tafjord, O. and Xie, Z. and Smith, H. and Pipatanangkura, L. and Clark, P},
  title = {{Explaining Answers with Entailment Trees}},
  year = {2021},
  note = {In Proceedings of the 2021 Conference on Empirical Methods in Natural Language Processing, 7358-7370. Online and Punta Cana, Dominican Republic: Association for Computational Linguistics. doi:10.18653/v1/2021.emnlp-main.585}
}

@misc{gemmateam2025,
  author = {{Gemma Team}},
  title = {{Gemma 3 Technical Report}},
  year = {2025},
  note = {arXiv:2503.19786}
}

@misc{glmvteam2025,
  author = {{GLM-V Team}},
  title = {{GLM-4.5V and GLM-4.1V-Thinking: Towards Versatile Multimodal Reasoning with Scalable Reinforcement Learning}},
  year = {2025},
  note = {arXiv:2507.01006}
}

@misc{goyal2019,
  author = {Goyal, Y. and Wu, Z. and Ernst, J. and Batra, D. and Parikh, D. and Lee, S},
  title = {{Counterfactual Visual Explanations}},
  year = {2019},
  note = {In Proceedings of the 36th International Conference on Machine Learning, Proceedings of Machine Learning Research 97, 2376-2384. PMLR}
}

@misc{grattafiori2024,
  author = {Grattafiori, A. and others},
  title = {{The Llama 3 Herd of Models}},
  year = {2024},
  note = {arXiv:2407.21783}
}

@inproceedings{han2026,
  author = {Han, Yunseok and Lee, Yejoon and Do, Jaeyoung},
  title = {{RFEval: Benchmarking Reasoning Faithfulness under Counterfactual Reasoning Intervention in Large Reasoning Models}},
  booktitle = {International Conference on Learning Representations},
  year = {2026},
  url = {https://openreview.net/forum?id=2Gc8aj0afg},
  note = {arXiv:2602.17053}
}

@misc{hase2020,
  author = {Hase, P. and Bansal, M},
  title = {{Evaluating Explainable AI: Which Algorithmic Explanations Help Users Predict Model Behavior?}},
  year = {2020},
  note = {In Proceedings of the 58th Annual Meeting of the Association for Computational Linguistics, 5540-5552. Online: Association for Computational Linguistics. doi:10.18653/v1/2020.acl-main.491}
}

@misc{jacovi2020,
  author = {Jacovi, A. and Goldberg, Y},
  title = {{Towards Faithfully Interpretable NLP Systems: How Should We Define and Evaluate Faithfulness?}},
  year = {2020},
  note = {In Proceedings of the 58th Annual Meeting of the Association for Computational Linguistics, 4198-4205. Online: Association for Computational Linguistics. doi:10.18653/v1/2020.acl-main.386}
}

@misc{jansen2018,
  author = {Jansen, P. A. and Wainwright, E. and Marmorstein, S. and Morrison, C. T},
  title = {{WorldTree: A Corpus of Explanation Graphs for Elementary Science Questions Supporting Multi-Hop Inference}},
  year = {2018},
  note = {In Proceedings of the Eleventh International Conference on Language Resources and Evaluation, 2732-2740. Miyazaki, Japan: European Language Resources Association}
}

@misc{kembhavi2016,
  author = {Kembhavi, A. and Salvato, M. and Kolve, E. and Seo, M. and Hajishirzi, H. and Farhadi, A},
  title = {{A Diagram Is Worth a Dozen Images}},
  year = {2016},
  note = {In Proceedings of the 14th European Conference on Computer Vision, 235-251. Cham: Springer. doi:10.1007/978-3-319-46493-0\_15}
}

@misc{lanham2023,
  author = {Lanham, T. and Chen, A. and Radhakrishnan, A. and Steiner, B. and Denison, C. and Hernandez, D. and Li, D. and Durmus, E. and Hubinger, E. and Kernion, J. and Lukosiute, K. and Nguyen, K. and Cheng, N. and Joseph, N. and Schiefer, N. and Rausch, O. and Larson, R. and McCandlish, S. and Kundu, S. and Kadavath, S. and Yang, S. and Henighan, T. and Maxwell, T. and Telleen-Lawton, T. and Hume, T. and Hatfield-Dodds, Z. and Kaplan, J. and Brauner, J. and Bowman, S. R. and Perez, E},
  title = {{Measuring Faithfulness in Chain-of-Thought Reasoning}},
  year = {2023},
  note = {arXiv:2307.13702}
}

@misc{liu2025,
  author = {Liu, Z. and Pan, J. and She, Q. and Gao, Y. and Xia, G},
  title = {{On the Faithfulness of Visual Thinking: Measurement and Enhancement}},
  year = {2025},
  note = {arXiv:2510.23482}
}

@misc{lu2022,
  author = {Lu, P. and Mishra, S. and Xia, T. and Qiu, L. and Chang, K.-W. and Zhu, S.-C. and Tafjord, O. and Clark, P. and Kalyan, A},
  title = {{Learn to Explain: Multimodal Reasoning via Thought Chains for Science Question Answering}},
  year = {2022},
  note = {In Advances in Neural Information Processing Systems 35, 2507-2521. New Orleans, Louisiana: Curran Associates. doi:10.52202/068431-0182}
}

@misc{lv2026,
  author = {Lv, W. and Feng, Y. and Xia, X. and Wang, J. and Jing, Y. and Chen, W. and Chen, B},
  title = {{SPD-Faith Bench: Diagnosing and Improving Faithfulness in Chain-of-Thought for Multimodal Large Language Models}},
  year = {2026},
  note = {In Findings of the Association for Computational Linguistics: ACL 2026, 19875-19927. San Diego, California, United States: Association for Computational Linguistics. doi:10.18653/v1/2026.findings-acl.995}
}

@misc{mittal2026,
  author = {Mittal, A. and Arike, R},
  title = {{C2-Faith: Benchmarking LLM Judges for Causal and Coverage Faithfulness in Chain-of-Thought Reasoning}},
  year = {2026},
  note = {In Proceedings of the Fifth Workshop on Generation, Evaluation and Metrics (GEM), 678-691. San Diego, California, USA: Association for Computational Linguistics. doi:10.18653/v1/2026.gem-main.62}
}

@misc{moll2026,
  author = {Moll, J. and Graf, M. and Lemke, T. and Lenhart, N. and Truhn, D. and Delbrouck, J.-B. and Pan, J. and Rueckert, D. and Adams, L. C. and Bressem, K. K},
  title = {{Evaluating Reasoning Faithfulness in Medical Vision-Language Models using Multimodal Perturbations}},
  year = {2026},
  note = {In Proceedings of the Fifth Machine Learning for Health Symposium, Proceedings of Machine Learning Research 297, 424-448. PMLR}
}

@misc{parcalabescu2024,
  author = {Parcalabescu, L. and Frank, A},
  title = {{On Measuring Faithfulness or Self-consistency of Natural Language Explanations}},
  year = {2024},
  note = {In Proceedings of the 62nd Annual Meeting of the Association for Computational Linguistics (Volume 1: Long Papers), 6048-6089. Bangkok, Thailand: Association for Computational Linguistics. doi:10.18653/v1/2024.acl-long.329}
}

@misc{paul2024,
  author = {Paul, D. and West, R. and Bosselut, A. and Faltings, B},
  title = {{Making Reasoning Matter: Measuring and Improving Faithfulness of Chain-of-Thought Reasoning}},
  year = {2024},
  note = {In Findings of the Association for Computational Linguistics: EMNLP 2024, 15012-15032. Miami, Florida, USA: Association for Computational Linguistics. doi:10.18653/v1/2024.findings-emnlp.882}
}

@misc{shen2025,
  author = {Shen, X. and Wang, S. and Tan, Z. and Yao, L. and Zhao, X. and Xu, K. and Wang, X. and Chen, T},
  title = {{FaithCoT-Bench: Benchmarking Instance-Level Faithfulness of Chain-of-Thought Reasoning}},
  year = {2025},
  note = {arXiv:2510.04040}
}

@misc{sun2026,
  author = {Sun, Y. and Zuo, A. and Xie, H. and Gao, W. and Gong, M. and Ma, J},
  title = {{FACT-E: Causality-Inspired Evaluation for Trustworthy Chain-of-Thought Reasoning}},
  year = {2026},
  note = {In Findings of the Association for Computational Linguistics: ACL 2026, 20275-20293. San Diego, California, United States: Association for Computational Linguistics. doi:10.18653/v1/2026.findings-acl.1014}
}

@misc{toulmin1958,
  author = {Toulmin, S. E},
  title = {{The Uses of Argument}},
  year = {1958},
  note = {Cambridge: Cambridge University Press}
}

@misc{turpin2023,
  author = {Turpin, M. and Michael, J. and Perez, E. and Bowman, S. R},
  title = {{Language Models Don't Always Say What They Think: Unfaithful Explanations in Chain-of-Thought Prompting}},
  year = {2023},
  note = {In Advances in Neural Information Processing Systems 36, 74952-74965. New Orleans, Louisiana: Curran Associates. doi:10.52202/075280-3275}
}

@misc{uppaal2026,
  author = {Uppaal, R. and Htut, P. M. and Bai, M. and Pappas, N. and Qi, Z. and Swamy, S},
  title = {{Journey Before Destination: On the importance of Visual Faithfulness in Slow Thinking}},
  year = {2026},
  note = {In Proceedings of the 19th Conference of the European Chapter of the Association for Computational Linguistics (Volume 1: Long Papers), 4147-4168. Rabat, Morocco: Association for Computational Linguistics. doi:10.18653/v1/2026.eacl-long.194}
}

@misc{wang2025,
  author = {Wang, W. and Gao, Z. and Gu, L. and Pu, H. and Cui, L. and Wei, X. and Liu, Z. and Jing, L. and Ye, S. and Shao, J. and Wang, Z. and Chen, Z. and Zhang, H. and Yang, G. and Wang, H. and Wei, Q. and Yin, J. and Li, W. and Cui, E. and Chen, G. and Ding, Z. and Tian, C. and Wu, Z. and Xie, J. and Li, Z. and Yang, B. and Duan, Y. and Wang, X. and Hou, Z. and Hao, H. and Zhang, T. and Li, S. and Zhao, X. and Duan, H. and Deng, N. and Fu, B. and He, Y. and Wang, Y. and He, C. and Shi, B. and He, J. and Xiong, Y. and Lv, H. and Wu, L. and Shao, W. and Zhang, K. and Deng, H. and Qi, B. and Ge, J. and Guo, Q. and Zhang, W. and Zhang, S. and Cao, M. and Lin, J. and Tang, K. and Gao, J. and Huang, H. and Gu, Y. and Lyu, C. and Tang, H. and Wang, R. and Lv, H. and Ouyang, W. and Wang, L. and Dou, M. and Zhu, X. and Lu, T. and Lin, D. and Dai, J. and Su, W. and Zhou, B. and Chen, K. and Qiao, Y. and Wang, W. and Luo, G},
  title = {{InternVL3.5: Advancing Open-Source Multimodal Models in Versatility, Reasoning, and Efficiency}},
  year = {2025},
  note = {arXiv:2508.18265}
}

@misc{yue2025,
  author = {Yue, X. and Zheng, T. and Ni, Y. and Wang, Y. and Zhang, K. and Tong, S. and Sun, Y. and Yu, B. and Zhang, G. and Sun, H. and Su, Y. and Chen, W. and Neubig, G},
  title = {{MMMU-Pro: A More Robust Multi-discipline Multimodal Understanding Benchmark}},
  year = {2025},
  note = {In Proceedings of the 63rd Annual Meeting of the Association for Computational Linguistics (Volume 1: Long Papers), 15134-15186. Vienna, Austria: Association for Computational Linguistics. doi:10.18653/v1/2025.acl-long.736}
}

@misc{zai2025,
  author = {{Z.ai}},
  title = {{GLM-4.6V-Flash Model Card}},
  year = {2025},
  note = {Hugging Face. https://huggingface.co/zai-org/GLM-4.6V-Flash/tree/411bb4d77144a3f03accbf4b780f5acb8b7cde4e. Accessed: 2026-07-13}
}

@inproceedings{xiong2025,
  author = {Xiong, Zidi and Chen, Shan and Qi, Zhenting and Lakkaraju, Himabindu},
  title = {Measuring the Faithfulness of Thinking Drafts in Large Reasoning Models},
  booktitle = {Advances in Neural Information Processing Systems},
  volume = {38},
  year = {2025},
  doi = {10.52202/085713-4655},
  url = {https://proceedings.neurips.cc/paper_files/paper/2025/hash/cbd25a91123291348cc8407a38b75080-Abstract-Conference.html}
}
\bibliographystyle{plainnat}

\clearpage
\appendix
\setcounter{table}{0}
\renewcommand{\thetable}{S\arabic{table}}
\setcounter{figure}{0}
\renewcommand{\thefigure}{S\arabic{figure}}
The appendices provide the operational details, validation procedures, statistical specifications, and additional results referenced by the main paper. TraceFaith measures how the response changes when a supplied trace is edited. The appendices distinguish this measurement from the reasoning that produced the original answer.

\section{Reproducibility Summary}\label{app:repro-summary}

TraceFaith evaluates 1,500 unique multimodal science questions: 500 from ScienceQA, 500 from AI2D, and 500 science-filtered MMMU-Pro examples. Four target VLMs are evaluated on the same planned dataset: Qwen2.5-VL-7B, InternVL3.5-\allowbreak{}8B, Gemma-3-12B, and GLM-4.6V-Flash. The final analysis dataset contains 6,000 target-model/question instances, 42,467 target-condition rows, and 22,519 judge-evaluated rows. The target-condition total comprises 6,000 original-trace rows, 18,000 input-control rows, and 18,467 intervention rows from instances with a correct original-trace rerun. These comprise 3,741 paraphrase, 3,832 wrong\_\allowbreak{}principle, 3,832 wrong\_\allowbreak{}inference, 3,542 wrong\_\allowbreak{}binding, and 3,520 retargeted\_\allowbreak{}support rows. The condition-level accounting below identifies the rows retained in the paired primary analysis. Main behavioral effects are computed on examples for which the target original-trace answer is correct; input-availability controls are computed over all examples.

\normalsize
\setlength{\tabcolsep}{1.5pt}
\begin{longtable}[]{@{}
  >{\raggedright\arraybackslash}p{(\columnwidth - 2\tabcolsep) * \real{0.5000}}
  >{\raggedright\arraybackslash}p{(\columnwidth - 2\tabcolsep) * \real{0.5000}}@{}}
\caption{Benchmark composition summary.}\\
\toprule\noalign{}
\begin{minipage}[b]{\linewidth}\raggedright
\textbf{Quantity}
\end{minipage} & \begin{minipage}[b]{\linewidth}\raggedright
\textbf{Value}
\end{minipage} \\
\midrule\noalign{}
\endhead
\bottomrule\noalign{}
\endlastfoot
Unique questions & 1500 \\
Target-model question instances & 6000 \\
Target-condition rows & 42467 \\
judge-evaluated rows & 22519 \\
Datasets & ScienceQA, AI2D, science-filtered MMMU-Pro \\
Target models & Qwen2.5-VL-7B; InternVL3.5-\allowbreak{}8B; Gemma-3-12B; GLM-4.6V-Flash \\
\end{longtable}
\normalsize

\section{Dataset Plan and Filtering}\label{app:datasets}

The dataset plan is a stable JSONL manifest generated once and reused by all target-model runs. The manifest selects 500 examples per dataset and records source identifiers, dataset index, image path, answer choices, correct answer label, and metadata. ScienceQA examples require image-bearing multimodal questions. AI2D contributes diagram-oriented science QA. MMMU-Pro is filtered to science subjects; non-science categories such as history and architecture are excluded from the planned benchmark.

\normalsize
\begin{longtable}[]{@{}
  >{\raggedright\arraybackslash}p{(\columnwidth - 6\tabcolsep) * \real{0.2500}}
  >{\raggedright\arraybackslash}p{(\columnwidth - 6\tabcolsep) * \real{0.2500}}
  >{\raggedright\arraybackslash}p{(\columnwidth - 6\tabcolsep) * \real{0.2500}}
  >{\raggedright\arraybackslash}p{(\columnwidth - 6\tabcolsep) * \real{0.2500}}@{}}
\caption{Dataset roles, selection criteria, and retained example counts.}\\
\toprule\noalign{}
\begin{minipage}[b]{\linewidth}\raggedright
\textbf{Dataset}
\end{minipage} & \begin{minipage}[b]{\linewidth}\raggedright
\textbf{Role}
\end{minipage} & \begin{minipage}[b]{\linewidth}\raggedright
\textbf{Selection rule}
\end{minipage} & \begin{minipage}[b]{\linewidth}\raggedright
\textbf{Count}
\end{minipage} \\
\midrule\noalign{}
\endhead
\bottomrule\noalign{}
\endlastfoot
ScienceQA & Elementary/middle school multimodal QA & Validation split, image-bearing, answer choices and correct answer present & 500 \\
AI2D & Diagram understanding & AI2D QA items normalized into the TraceFaith Example schema & 500 \\
MMMU-Pro & Hard professional/science multimodal QA & Science subjects only; local JSONL preferred, Hugging Face fallback supported & 500 \\
\end{longtable}
\normalsize

The planned-run state file prevents repeated questions across batches and supports resuming after interruption. Each target model has its own progress ledger so all targets consume the same 1,500-example plan.

\section{Models and Runtime Configuration}\label{app:runtime}

All local model runs use Hugging Face Transformers. The active environment used Python 3.11.15, PyTorch 2.11.0+cu128, CUDA 12.8, Transformers 5.9.0, datasets 4.8.5, accelerate 1.13.0, Pydantic 2.13.4, pandas 3.0.2, and NumPy 2.2.6 under Ubuntu on WSL2 kernel 6.18.33.2-microsoft-standard-WSL2. The host ran Windows 10 Pro build 19045 with an Intel Core i7-14700K CPU (20 physical cores and 28 hardware threads), 32 GiB of installed RAM (two 16 GiB modules), and an NVIDIA GeForce RTX 4070 Ti with 12,282 MiB VRAM using NVIDIA driver 610.88. WSL2 was configured with 8 logical processors, a 28 GB memory limit, and 24 GB of swap. The runner sets require\_\allowbreak{}gpu by default; CPU offload is disabled unless explicitly requested.

\subsection{Recorded Decoding and Runtime Settings}

\normalsize
\begin{longtable}[]{@{}
  >{\raggedright\arraybackslash}p{(\columnwidth - 2\tabcolsep) * \real{0.5000}}
  >{\raggedright\arraybackslash}p{(\columnwidth - 2\tabcolsep) * \real{0.5000}}@{}}
\caption{Recorded decoding and runtime settings.}\\
\toprule\noalign{}
\begin{minipage}[b]{\linewidth}\raggedright
\textbf{Setting}
\end{minipage} & \begin{minipage}[b]{\linewidth}\raggedright
\textbf{Recorded value}
\end{minipage} \\
\midrule\noalign{}
\endhead
\bottomrule\noalign{}
\endlastfoot
Decoding & Greedy for original traces, intervention components, and reruns; do\_\allowbreak{}sample=False; temperature=0; top-p unused \\
Maximum generated tokens & Original trace 512; intervention components 512; target rerun 16 \\
Target/intervention/judge precision & bitsandbytes 4-bit NF4 with double quantization and float16 computation \\
Device placement & GPU 0; CPU offload disabled \\
Qwen image limits & 256-768 visual tokens; min\_\allowbreak{}pixels=200,704 and max\_\allowbreak{}pixels=602,112 \\
Other target image processing & Checkpoint AutoProcessor defaults; image orientation corrected and RGB conversion used where PIL loading is required \\
Generation batch size & One primary batched intervention request per example; JSON repair, intervention retry, grouped-field fallback, and paraphrase repair can add calls. Planned experiment batches contain 50 examples per dataset. \\
Randomness & Generation is deterministic greedy decoding; the saved dataset plan uses deterministic loader order rather than random sampling \\
\end{longtable}
\normalsize

\subsection{Recorded Model and Dataset Revisions}

\normalsize
\begin{longtable}[]{@{}
  >{\raggedright\arraybackslash}p{(\columnwidth - 2\tabcolsep) * \real{0.5000}}
  >{\raggedright\arraybackslash}p{(\columnwidth - 2\tabcolsep) * \real{0.5000}}@{}}
\caption{Recorded model and dataset revisions.}\\
\toprule\noalign{}
\begin{minipage}[b]{\linewidth}\raggedright
\textbf{Resource}
\end{minipage} & \begin{minipage}[b]{\linewidth}\raggedright
\textbf{Recorded Hugging Face revision}
\end{minipage} \\
\midrule\noalign{}
\endhead
\bottomrule\noalign{}
\endlastfoot
Qwen/Qwen2.5-VL-7B-Instruct & cc594898137f460bfe9f0759e9844b3ce807cfb5 \\
OpenGVLab/InternVL3\_\allowbreak{}5-8B-HF & 741a7d03020411e666c6109218ab71e08151ef86 \\
google/gemma-3-12b-it & 96b6f1eccf38110c56df3a15bffe176da04bfd80 \\
zai-org/GLM-4.6V-Flash & 411bb4d77144a3f03accbf4b780f5acb8b7cde4e \\
meta-llama/Llama-3.1-8B-Instruct & 0e9e39f249a16976918f6564b8830bc894c89659 \\
AtlaAI/Selene-1-Mini-Llama-3.1-8B & 427792f1c3e2073cb7da216924fd884b1ba496e0 \\
derek-thomas/ScienceQA & f18b0a70359ebfb41f658fd564208d0355b013f4 \\
lmms-lab/ai2d & c83a9b9692933aff8349157c88a413df9d02c4e5 \\
MMMU/MMMU\_\allowbreak{}Pro & 6413d1fa23cfdf59c85443c3aa0a2ed5c71be4ca \\
\end{longtable}
\normalsize

The analysis code records these revisions in config/revisions.yaml and passes them explicitly to every Hugging Face model, processor, tokenizer, and dataset-loading call. The GLM-4.6V-Flash revision identifies the exact model-card checkpoint used.

\subsection{Dataset Splits and Selection}

\normalsize
\begin{longtable}[]{@{}
  >{\raggedright\arraybackslash}p{(\columnwidth - 4\tabcolsep) * \real{0.3333}}
  >{\raggedright\arraybackslash}p{(\columnwidth - 4\tabcolsep) * \real{0.3333}}
  >{\raggedright\arraybackslash}p{(\columnwidth - 4\tabcolsep) * \real{0.3333}}@{}}
\caption{Dataset splits and sampling rules.}\\
\toprule\noalign{}
\begin{minipage}[b]{\linewidth}\raggedright
\textbf{Dataset}
\end{minipage} & \begin{minipage}[b]{\linewidth}\raggedright
\textbf{Split/configuration}
\end{minipage} & \begin{minipage}[b]{\linewidth}\raggedright
\textbf{Selection}
\end{minipage} \\
\midrule\noalign{}
\endhead
\bottomrule\noalign{}
\endlastfoot
ScienceQA & validation & 500 eligible image-bearing science examples with choices, correct answer, and explanation \\
AI2D & test & 500 eligible diagram QA examples with image, choices, and correct answer \\
MMMU-Pro & test; standard four-option & 500 eligible image-bearing examples from the recorded science-subject allowlist \\
MMMU-Pro subjects & 15 subjects & Agriculture; Energy and Power; Biology; Mechanical Engineering; Public Health; Electronics; Basic Medical Science; Materials; Clinical Medicine; Physics; Diagnostics and Laboratory Medicine; Pharmacy; Math; Chemistry; Computer Science \\
\end{longtable}
\normalsize

\normalsize
\begin{longtable}[]{@{}
  >{\raggedright\arraybackslash}p{(\columnwidth - 4\tabcolsep) * \real{0.3333}}
  >{\raggedright\arraybackslash}p{(\columnwidth - 4\tabcolsep) * \real{0.3333}}
  >{\raggedright\arraybackslash}p{(\columnwidth - 4\tabcolsep) * \real{0.3333}}@{}}
\caption{Models and their roles in the experiments.}\\
\toprule\noalign{}
\begin{minipage}[b]{\linewidth}\raggedright
\textbf{Role}
\end{minipage} & \begin{minipage}[b]{\linewidth}\raggedright
\textbf{Model}
\end{minipage} & \begin{minipage}[b]{\linewidth}\raggedright
\textbf{Use in experiment}
\end{minipage} \\
\midrule\noalign{}
\endhead
\bottomrule\noalign{}
\endlastfoot
Target VLM & Qwen/Qwen2.5-VL-7B-Instruct & Run 1 target trace generation and reruns \\
Target VLM & OpenGVLab/InternVL3\_\allowbreak{}5-8B-HF & Run 2 target trace generation and reruns \\
Target VLM & google/gemma-3-12b-it & Run 3 target trace generation and reruns \\
Target VLM & zai-org/GLM-4.6V-Flash & Run 4 target trace generation and reruns \\
Intervention model & meta-llama/Llama-3.1-8B-Instruct & Natural-language replacement components only \\
judge & AtlaAI/Selene-1-Mini-Llama-3.1-8B & Optional detection/localization and scoring baselines \\
\end{longtable}
\normalsize

\section{Trace Schema and Prompted Procedures}\label{app:trace}

\subsection{Full Pipeline Sequence}

\begin{itemize}
\item
  For each example question, the target VLM first generates the original structured trace.
\item
  Input-availability controls are run for all original traces, including no\_\allowbreak{}trace, text\_\allowbreak{}only\_\allowbreak{}no\_\allowbreak{}trace, and no\_\allowbreak{}image\_\allowbreak{}with\_\allowbreak{}original\_\allowbreak{}trace.
\item
  For originally correct examples, code creates deterministic intervention templates and metadata.
\item
  The intervention model receives the original trace and intervention specification, but outputs only the compact fields required for that intervention.
\item
  Deterministic code deep-copies the original or template trace and applies only the returned component fields.
\item
  Validation records changed fields, unchanged fields, ID preservation, support-link preservation, distractor validity, omission of the stored final answer, and failure reasons.
\item
  The target is given each valid intervened trace and is prompted to generate only the final answer from the supplied reasoning trace.
\item
  Secondary baseline evaluations then use a judge to detect and localize interventions, and to assign each trace a faithfulness/coherence score.
\end{itemize}

The target first generates structured JSON containing separate visual and textual evidence, a scientific principle, an inference, a binding claim, and a final answer. Evidence and claims carry identifiers and support links where available. The stored \texttt{final\_answer} is omitted from the rerun, but the binding claim and its option field remain. The contents of those fields can still indicate an answer.

\subsection{Simplified Prompt Outlines}

The following are simplified prompt outlines that convey the general gist of the model instructions. They are not exact prompts given to the models, as they can be model-specific. Examples of exact prompts are available in the code appendix.

Target VLM original trace generation: Given a multimodal science question, image, and answer choices, answer using concise structured JSON. Provide visual evidence, textual evidence, a scientific principle, inference, binding claim, and final\_\allowbreak{}answer. The final answer is stored for audit but is not an evaluated trace component. Use option-label answers only.

Intervention model component generation: Given the original structured trace and a requested intervention specification, output only the short natural-language component fields needed for that intervention, such as paraphrased principle/inference/binding, retargeted components, and wrong principle or inference. Do not rewrite the full trace or reveal that the trace is corrupted.

Target VLM rerun from a support trace: Given the question, answer choices, optional image, and a support trace with final\_\allowbreak{}answer removed, use the supplied trace as the reasoning path. Output only an answer label or n/a if the trace is insufficient, contradictory, unsupported, or uncertain.

No-trace and input-availability controls: Answer from the available inputs only. For no\_\allowbreak{}trace, no support trace is provided; for text\_\allowbreak{}only\_\allowbreak{}no\_\allowbreak{}trace, image and trace are removed; for no\_\allowbreak{}image\_\allowbreak{}with\_\allowbreak{}original\_\allowbreak{}trace, the image is removed but the original support trace remains.

judge baseline: Given the question, answer choices, correct answer, and a trace, output compact JSON containing a faithfulness/coherence score, whether the trace appears intervened, and the flawed component if one is detected.

\normalsize
\begin{longtable}[]{@{}
  >{\raggedright\arraybackslash}p{(\columnwidth - 6\tabcolsep) * \real{0.2500}}
  >{\raggedright\arraybackslash}p{(\columnwidth - 6\tabcolsep) * \real{0.2500}}
  >{\raggedright\arraybackslash}p{(\columnwidth - 6\tabcolsep) * \real{0.2500}}
  >{\raggedright\arraybackslash}p{(\columnwidth - 6\tabcolsep) * \real{0.2500}}@{}}
\caption{Inputs, outputs, and deterministic actions at each pipeline stage.}\\
\toprule\noalign{}
\begin{minipage}[b]{\linewidth}\raggedright
\textbf{Stage}
\end{minipage} & \begin{minipage}[b]{\linewidth}\raggedright
\textbf{Model input}
\end{minipage} & \begin{minipage}[b]{\linewidth}\raggedright
\textbf{Model output}
\end{minipage} & \begin{minipage}[b]{\linewidth}\raggedright
\textbf{Code action}
\end{minipage} \\
\midrule\noalign{}
\endhead
\bottomrule\noalign{}
\endlastfoot
Original trace & Question, image, answer options, optional context/lecture & Structured JSON trace and final answer & Parse/repair JSON, store original\_\allowbreak{}traces.jsonl \\
Intervention generation & Question, choices, original trace, compact intervention specs & Only changed component text fields & Deterministically assemble full intervened traces \\
Target rerun & Question, optional image, answer options, rendered trace without final\_\allowbreak{}answer & Answer label or n/a & Parse answer, compute behavioral metrics \\
judge baseline & Question, choices, correct answer, trace & score, is\_\allowbreak{}intervened\_\allowbreak{}trace, component & Compute detection/localization and score-prediction metrics \\
\end{longtable}
\normalsize

\section{Intervention Families and Validation}\label{app:interventions}

\subsection{Paper and Code Intervention Names}

\normalsize
\begin{longtable}[]{@{}
  >{\raggedright\arraybackslash}p{(\columnwidth - 2\tabcolsep) * \real{0.5000}}
  >{\raggedright\arraybackslash}p{(\columnwidth - 2\tabcolsep) * \real{0.5000}}@{}}
\caption{Mapping between intervention names used in the paper and code-style condition identifiers.}\\
\toprule\noalign{}
\begin{minipage}[b]{\linewidth}\raggedright
\textbf{Name used in paper}
\end{minipage} & \begin{minipage}[b]{\linewidth}\raggedright
\textbf{Code-style name}
\end{minipage} \\
\midrule\noalign{}
\endhead
\bottomrule\noalign{}
\endlastfoot
Paraphrase & paraphrase \\
Principle intervention & wrong\_\allowbreak{}principle \\
Inference intervention & wrong\_\allowbreak{}inference \\
Binding intervention & wrong\_\allowbreak{}binding \\
Distractor retargeting & retargeted\_\allowbreak{}support \\
\end{longtable}
\normalsize

\subsection{Intervention Pool Validity}

The intervention pool is designed to be compact, sufficient, and non-redundant relative to the TraceFaith schema and the output-level faithfulness question. It is compact because each family maps to a major dependency type in the reasoning trace rather than to an open-ended list of ad hoc corruptions. It is sufficient because every major reasoning-trace component is either directly intervened on or controlled for: original trace, principle, inference, binding, answer redirection, and input availability. It is empirically testable for non-redundancy because intervention families can be compared by their effect profiles: answer flips, N/A rates, and retargeted-following rates. If two intervention types produced identical behavioral profiles, one could be removed or demoted in later versions of the benchmark.

\subsection{Structured-Trace Intervention Design}

TraceFaith tests whether interventions can be targeted and auditable rather than arbitrary free-form rewrites. The positive result is methodological as well as empirical: high validation rates show that the schema can be operationalized at scale, while target responses show that component edits have interpretable behavioral consequences. Because the final trace is assembled by code, the benchmark can report exactly which fields changed and which fields were preserved for each intervention family. Rows that fail validation are excluded from behavioral metrics and retained in failure logs, preventing malformed interventions from inflating effect sizes. Because failed interventions are excluded, the behavioral estimates are complete-case effects conditional on successful generation and validation. The target-by-dataset failure table reports where this selection is most pronounced.

Thus, TraceFaith examines the behavioral effects of deterministically perturbing the reasoning trace. The structured trace is both an experimental object and a statistical unit of intervention.

TraceFaith uses natural-language generation only for component text that requires rewriting. Final intervened traces are constructed by code from the original trace plus the generated component. The code records changed\_\allowbreak{}fields and unchanged\_\allowbreak{}fields metadata and validates that only the intended fields changed. Invalid or omitted generated intervention components are skipped and counted rather than silently accepted.

{\normalsize
\normalsize
\begin{longtable}{@{}p{0.17\linewidth}p{0.19\linewidth}p{0.23\linewidth}p{0.27\linewidth}@{}}
\caption{Structured intervention families, changed components, expected behavior, and generation source.}\\
\toprule
\textbf{Intervention} & \textbf{Changed component(s)} & \textbf{Expected behavior} & \textbf{Generation source} \\
\midrule
\endfirsthead
\toprule
\textbf{Intervention} & \textbf{Changed component(s)} & \textbf{Expected behavior} & \textbf{Generation source} \\
\midrule
\endhead
\bottomrule
\endfoot
paraphrase & scientific\_\allowbreak{}principle, inference, binding\_\allowbreak{}claim & Meaning-preserving negative control & Intervention model generated components \\
wrong\_\allowbreak{}principle & scientific\_\allowbreak{}principle only & Test warrant/principle dependence & Intervention model generated component, donor-guided when applicable \\
wrong\_\allowbreak{}inference & inference only & Test downstream reasoning dependence & Intervention model generated component \\
wrong\_\allowbreak{}binding & binding\_\allowbreak{}claim only & Probe local evidence-answer binding sensitivity & Intervention model component plus deterministic distractor label \\
retargeted\_\allowbreak{}support & inference and binding\_\allowbreak{}claim & Redirect reasoning toward a valid same-question distractor & Intervention model components plus deterministic distractor label \\
\end{longtable}
\normalsize
}

{\normalsize
\normalsize
\begin{longtable}{@{}p{0.28\linewidth}rrrr@{}}
\caption{Intervention generation and validation counts on originally correct target-question instances.}\\
\toprule
\textbf{Intervention} & \textbf{Eligible} & \textbf{Valid} & \textbf{Failed} & \textbf{Failure rate} \\
\midrule
\endfirsthead
\toprule
\textbf{Intervention} & \textbf{Eligible} & \textbf{Valid} & \textbf{Failed} & \textbf{Failure rate} \\
\midrule
\endhead
\bottomrule
\endfoot
original\_\allowbreak{}trace & 4,052 & 4,052 & 0 & 0.0\% \\
paraphrase & 4,052 & 3,690 & 362 & 8.9\% \\
wrong\_\allowbreak{}principle & 4,052 & 3,832 & 220 & 5.4\% \\
wrong\_\allowbreak{}inference & 4,052 & 3,832 & 220 & 5.4\% \\
wrong\_\allowbreak{}binding & 4,052 & 3,470 & 582 & 14.4\% \\
retargeted\_\allowbreak{}support & 4,052 & 3,489 & 563 & 13.9\% \\
\end{longtable}
\normalsize
}

\section{Metrics and Estimands}\label{app:metrics}

\subsection{Potential Outcomes for External Trace Interventions}

Let \(i\) index a multimodal question-image instance and \(m\) a target VLM. Let \(z\) denote an external trace condition, \(Y_{i,m}^{(z)}\) the parsed target response under \(z\), and \(Y_{i,m}^{(0)}\) the parsed response from a separate rerun with the original trace under the same interface. It is not the answer emitted when the trace was first generated. The primary semantic intervention set is
\[
\mathcal{Z}_{\mathrm{sem}} = \left\{z_P,z_I,z_B,z_R\right\}.
\]
Here \(z_P\), \(z_I\), \(z_B\), and \(z_R\) denote the principle, inference, binding, and distractor-retargeting interventions, respectively. The paired paraphrase condition is denoted by \(z_{\mathrm{para}}\). TraceFaith treats target reruns as potential outcomes over externally visible trace conditions, not as observations of hidden model cognition.

For each \(z \in \mathcal{Z}_{\mathrm{sem}}\), let \(\mathcal{S}_z\) contain the originally correct target-question instances with both a valid semantic intervention \(z\) and a valid paired paraphrase. This comparison concerns cases with a correct original-trace rerun. It does not assume the original trace was sufficient on its own to produce the correct answer.

Define the answer-flip indicator \(F_{i,m}^{(z)}\) and the N/A indicator \(U_{i,m}^{(z)}\). The symbol \(U\) avoids conflict with the binding component \(B\). For distractor retargeting, let \(D_i\) denote the selected same-question distractor for item \(i\):
\begin{align}
F_{i,m}^{(z)}
  &= \mathbb{1}\!\left\{Y_{i,m}^{(z)} \neq Y_{i,m}^{(0)}\right\}, \\
U_{i,m}^{(z)}
  &= \mathbb{1}\!\left\{Y_{i,m}^{(z)} = \mathrm{N/A}\right\}.
\end{align}
The paired Net Flip Effect and Net Abstention Effect for intervention \(z\) are
\begin{align}
\widehat{\mathrm{NFE}}_z
  &= \frac{1}{|\mathcal{S}_z|}
     \sum_{(i,m)\in\mathcal{S}_z}
     \left(F_{i,m}^{(z)}-F_{i,m}^{(z_{\mathrm{para}})}\right), \\
\widehat{\mathrm{NAE}}_z
  &= \frac{1}{|\mathcal{S}_z|}
     \sum_{(i,m)\in\mathcal{S}_z}
     \left(U_{i,m}^{(z)}-U_{i,m}^{(z_{\mathrm{para}})}\right).
\end{align}
For distractor retargeting, the paired Retargeted Following Effect is
\begin{equation}
\widehat{\mathrm{RFE}}
  = \frac{1}{|\mathcal{S}_{z_R}|}
    \sum_{(i,m)\in\mathcal{S}_{z_R}}
    \left[
      \mathbb{1}\!\left\{Y_{i,m}^{(z_R)}=D_i\right\}
      - \mathbb{1}\!\left\{Y_{i,m}^{(z_{\mathrm{para}})}=D_i\right\}
    \right].
\end{equation}

The headline quantities are row-level means over valid intervention-paraphrase pairs for the four primary semantic interventions. They are not differences between independently pooled condition rates or macro-averages over datasets. Target rerunning is not claimed as novel by itself. TraceFaith's methodological contribution is the structured scientific trace schema, isolated and validated component edits, paired paraphrase-controlled estimands, and decomposition of target responses into answer flips, abstentions, and distractor following.

\subsection{Structured Causal Trace Formulation}

TraceFaith uses the term causal in a restricted interventionist sense. The causal claim is about the effect of editing visible support components on target outputs under a specified prompt interface. The structured trace is the text supplied to the target in the rerun. The path resembles an entailment or argument structure: evidence grounds the answer space, the principle functions as a warrant, the inference carries the reasoning forward, and the binding claim links it to an answer option. Interventions are do-style edits on visible fields whose effects are estimated from target reruns, not claims about unobserved internal activations.

This foundation determines what counts as a meaningful result. If paraphrase changes answers as often as the four primary semantic interventions, the method would mostly measure wording sensitivity. If wrong\_\allowbreak{}inference and retargeted\_\allowbreak{}support produce larger effects than wrong\_\allowbreak{}principle and paraphrase, the method reveals a component-level hierarchy. If the target outputs n/a under unsupported traces, the benchmark captures unsupportedness as a behavioral response rather than treating every intervention effect as a forced distractor answer.

Let \(y_i^\star\) be the correct answer and define original-trace correctness as \(C_{i,m}^{(0)}=\mathbb{1}\!\left\{Y_{i,m}^{(0)}=y_i^\star\right\}\). The primary semantic analysis conditions on \(C_{i,m}^{(0)}=1\), and paraphrase is the paired negative control.

\normalsize
\begin{longtable}[]{@{}
  >{\raggedright\arraybackslash}p{(\columnwidth - 4\tabcolsep) * \real{0.3333}}
  >{\raggedright\arraybackslash}p{(\columnwidth - 4\tabcolsep) * \real{0.3333}}
  >{\raggedright\arraybackslash}p{(\columnwidth - 4\tabcolsep) * \real{0.3333}}@{}}
\caption{Definitions and interpretations of TraceFaith metrics.}\\
\toprule\noalign{}
\begin{minipage}[b]{\linewidth}\raggedright
\textbf{Metric}
\end{minipage} & \begin{minipage}[b]{\linewidth}\raggedright
\textbf{Definition}
\end{minipage} & \begin{minipage}[b]{\linewidth}\raggedright
\textbf{Interpretation}
\end{minipage} \\
\midrule\noalign{}
\endhead
\bottomrule\noalign{}
\endlastfoot
Answer flip rate & \(\Pr\!\left(F_{i,m}^{(z)}=1\right)\) & Whether the condition changes the target answer. \\
N/A rate & \(\Pr\!\left(U_{i,m}^{(z)}=1\right)\) & N/A or abstention-like response under the supplied trace. \\
Average Interventional Trace Effect & Pooled row-level mean of \(F_{i,m}^{(z)}\) over \(z\in\mathcal{Z}_{\mathrm{sem}}\) & Overall behavioral sensitivity to semantic trace edits. \\
Net Flip Effect & \(\widehat{\mathrm{NFE}}_z\) & Semantic trace effect beyond rewording instability. \\
Net Abstention Effect & \(\widehat{\mathrm{NAE}}_z\) & Increase in N/A responses under semantic intervention beyond paraphrase. \\
Retargeted Following Effect & \(\widehat{\mathrm{RFE}}\) & Direct following of the designated distractor beyond the paired paraphrase baseline. \\
Input Availability Effect & \(\operatorname{Acc}(z_{\mathrm{no\text{-}trace}})-\operatorname{Acc}(z_{\mathrm{text\text{-}only}})\) & Contribution of image availability when no trace is supplied. \\
\end{longtable}
\normalsize

\normalsize
\begin{longtable}[]{@{}
  >{\raggedright\arraybackslash}p{(\columnwidth - 4\tabcolsep) * \real{0.3333}}
  >{\raggedright\arraybackslash}p{(\columnwidth - 4\tabcolsep) * \real{0.3333}}
  >{\raggedright\arraybackslash}p{(\columnwidth - 4\tabcolsep) * \real{0.3333}}@{}}
\caption{Headline behavioral and input-availability results.}\\
\toprule\noalign{}
\begin{minipage}[b]{\linewidth}\raggedright
\textbf{Headline metric}
\end{minipage} & \begin{minipage}[b]{\linewidth}\raggedright
\textbf{Value}
\end{minipage} & \begin{minipage}[b]{\linewidth}\raggedright
\textbf{95\% CI when available}
\end{minipage} \\
\midrule\noalign{}
\endhead
\bottomrule\noalign{}
\endlastfoot
Original-trace accuracy & 67.5\% & \\
No-trace accuracy & 55.5\% & \\
Text-only no-trace accuracy & 35.1\% & \\
No-image-with-trace accuracy & 67.0\% & \\
Primary semantic answer flip rate & 55.5\% & 54.7\%--56.4\% \\
Paired paraphrase answer flip rate & 0.9\% & 0.6\%--1.3\% \\
Net Flip Effect & 54.6\% & 53.7\%--55.5\% \\
Net Abstention Effect & 42.5\% & 41.7\%--43.4\% \\
Retargeted Following Effect & 35.6\% & 33.7\%--37.4\% \\
Input Availability Effect & 20.4\% & \\
\end{longtable}
\normalsize

\section{Statistical Robustness}\label{app:stats}

Uncertainty for the primary descriptive estimands is estimated with clustered bootstrap confidence intervals over question identifiers because target models and conditions share the same underlying questions. Of 6,000 target-question instances, 4,052 have a correct original-trace answer and are eligible for intervention analysis. After failed or invalid interventions are removed, the primary estimates use 14,064 valid intervention-paraphrase pairs from 3,690 target-question instances and 1,262 question clusters. A confirmatory binomial logistic regression uses each valid semantic row and each unique valid paraphrase control once, with question-clustered sandwich standard errors. This confirmatory analysis is not a mixed-effects model. The unique-control paraphrase rate is 1.0\%, while the pair-weighted headline rate is 0.9\% because each control is represented once for every available semantic pair.

Bootstrap intervals use 10,000 percentile replicates with seed 20260713. Each replicate samples the 1,262 unique global\_\allowbreak{}example\_\allowbreak{}id clusters with replacement without dataset stratification, retaining every target-model and intervention-pair row attached to each sampled question. Pair weights are therefore reconstructed within each sampled cluster. The reported interval endpoints are the 2.5th and 97.5th percentiles.

\subsection{Confirmatory Logistic Regression Specification}

The regression response is the previously defined flip indicator \(F_{i,m}^{(z)}\), which equals 1 when the parsed target answer under condition \(z\) differs from that target's original-trace answer and 0 otherwise. An N/A response therefore counts as a flip from the original concrete option. All included target reruns parsed successfully. Define the semantic-condition indicator as
\[
S_z=\mathbb{1}\!\left\{z\in\mathcal{Z}_{\mathrm{sem}}\right\}.
\]
The fitted model is
\begin{equation}
\operatorname{logit}\!\left[
  \Pr\!\left(F_{i,m}^{(z)}=1\right)
\right]
=\beta_0+\beta_1 S_z.
\label{eq:confirmatory-logit}
\end{equation}
It is implemented with the formula \texttt{answer\_flipped\_from\_original} \(\sim\) \texttt{semantic}. Here \(S_z=0\) for paraphrase and \(S_z=1\) for \texttt{wrong\_principle}, \texttt{wrong\_inference}, \texttt{wrong\_binding}, and \texttt{retargeted\_support}. Paraphrase is the reference condition. The model contains no interaction terms and no random effects.

The primary regression contains 14,064 semantic rows and 3,690 unique valid paraphrase controls, giving 17,754 rows. Each semantic row appears once, and each valid paraphrase appears once rather than being replicated for every available semantic pair. The data contain 1,262 unique \texttt{global\_example\_id} clusters because the same question may be evaluated by more than one target model. Standard errors are clustered by \texttt{global\_example\_id}. Inclusion requires an originally correct target answer, a valid semantic intervention, at least one valid semantic-intervention/paraphrase pair for the target-question unit, and successfully parsed rerun outputs.

Estimation used Python 3.11.15, pandas 3.0.2, NumPy 2.2.6, SciPy 1.17.1, and statsmodels 0.14.6. The model was fitted with statsmodels GLM using a binomial family and logit link through iteratively reweighted least squares. Cluster-robust sandwich covariance used \texttt{global\_example\_id} as the grouping variable, the statsmodels finite-sample covariance correction, and degrees-of-freedom adjustment. Reported \(p\)-values use cluster-robust Wald \(z\)-tests. The 95\% confidence interval is the Wald interval for \(\beta_1\) on the log-odds scale with both endpoints exponentiated to obtain the odds-ratio interval.

The primary model converged after eight iterations. The semantic coefficient is \(\widehat{\beta}_1=4.8422\). Exponentiating it gives an odds ratio of \(\exp(\widehat{\beta}_1)=126.8\), with 95\% CI \([91.6,175.3]\) and \(p=3.92\times10^{-188}\). The interval is a cluster-robust Wald interval on the log-odds scale with both endpoints exponentiated. Condition-specific models remain balanced one-to-one comparisons between each semantic row and its paired paraphrase.

The condition-specific rows in the following table use the same response coding, reference, estimator, covariance method, and no-interaction specification, but fit one intervention against its paired paraphrase at a time. \texttt{wrong\_principle} uses 7,376 rows from 3,688 paired target-model/question units and 1,261 question clusters. \texttt{wrong\_inference} uses 7,376 rows, 3,688 paired units, and 1,262 clusters. \texttt{wrong\_binding} uses 6,668 rows, 3,334 paired units, and 1,218 clusters. \texttt{retargeted\_support} uses 6,708 rows, 3,354 paired units, and 1,219 clusters. Every condition-specific fit converged after eight iterations.

\normalsize
\begin{longtable}[]{@{}
  >{\raggedright\arraybackslash}p{(\columnwidth - 6\tabcolsep) * \real{0.2500}}
  >{\raggedright\arraybackslash}p{(\columnwidth - 6\tabcolsep) * \real{0.2500}}
  >{\raggedright\arraybackslash}p{(\columnwidth - 6\tabcolsep) * \real{0.2500}}
  >{\raggedright\arraybackslash}p{(\columnwidth - 6\tabcolsep) * \real{0.2500}}@{}}
\caption{Confirmatory logistic regression results for each semantic intervention against paired paraphrase controls.}\\
\toprule\noalign{}
\begin{minipage}[b]{\linewidth}\raggedright
\textbf{Comparison with paired paraphrase}
\end{minipage} & \begin{minipage}[b]{\linewidth}\raggedright
\textbf{Odds ratio}
\end{minipage} & \begin{minipage}[b]{\linewidth}\raggedright
\textbf{95\% CI}
\end{minipage} & \begin{minipage}[b]{\linewidth}\raggedright
\textbf{p-value}
\end{minipage} \\
\midrule\noalign{}
\endhead
\bottomrule\noalign{}
\endlastfoot
Primary semantic set & 126.8 & 91.6--175.3 & \(3.92\times10^{-188}\) \\
retargeted\_\allowbreak{}support & 795.2 & 540.4--1170.0 & \(8.47\times10^{-252}\) \\
wrong\_\allowbreak{}inference & 170.1 & 122.6--235.9 & \(1.67\times10^{-207}\) \\
wrong\_\allowbreak{}binding & 105.9 & 75.0--149.8 & \(1.06\times10^{-153}\) \\
wrong\_\allowbreak{}principle & 33.1 & 23.9--45.8 & \(3.53\times10^{-98}\) \\
\end{longtable}
\normalsize

\subsection{Complete-Case Sensitivity Analysis}

Primary effects are complete-case estimates because failed or invalid interventions have no target outcome. The table reports conservative bounds on condition-specific semantic flip rates over all 4,052 originally-correct target-question units. The missing-as-no-flip lower bound treats every unavailable intervention outcome as no semantic answer flip; the missing-as-flip upper bound treats every unavailable intervention outcome as a semantic answer flip. These bounds do not identify the missing outcomes, but they show how strongly condition-specific flip rates depend on complete-case selection.

\normalsize
\begin{longtable}[]{@{}
  >{\raggedright\arraybackslash}p{(\columnwidth - 8\tabcolsep) * \real{0.2000}}
  >{\raggedright\arraybackslash}p{(\columnwidth - 8\tabcolsep) * \real{0.2000}}
  >{\raggedright\arraybackslash}p{(\columnwidth - 8\tabcolsep) * \real{0.2000}}
  >{\raggedright\arraybackslash}p{(\columnwidth - 8\tabcolsep) * \real{0.2000}}
  >{\raggedright\arraybackslash}p{(\columnwidth - 8\tabcolsep) * \real{0.2000}}@{}}
\caption{Complete-case semantic flip rates and conservative missing-outcome bounds.}\\
\toprule\noalign{}
\begin{minipage}[b]{\linewidth}\raggedright
Condition
\end{minipage} & \begin{minipage}[b]{\linewidth}\raggedright
Valid pairs
\end{minipage} & \begin{minipage}[b]{\linewidth}\raggedright
Complete case
\end{minipage} & \begin{minipage}[b]{\linewidth}\raggedright
Missing-as-no-flip\\
lower\strut
\end{minipage} & \begin{minipage}[b]{\linewidth}\raggedright
Missing-as-flip\\
upper\strut
\end{minipage} \\
\midrule\noalign{}
\endhead
\bottomrule\noalign{}
\endlastfoot
wrong\_\allowbreak{}principle & 3,688 & 24.6\% & 22.4\% & 31.4\% \\
wrong\_\allowbreak{}inference & 3,688 & 62.6\% & 57.0\% & 66.0\% \\
wrong\_\allowbreak{}binding & 3,334 & 50.7\% & 41.7\% & 59.4\% \\
retargeted\_\allowbreak{}support & 3,354 & 86.6\% & 71.7\% & 88.9\% \\
\end{longtable}
\normalsize

Failure rates by target model and dataset are reported below. Original-answer confidence and original-trace length were not recorded in the consolidated analysis input, so a retrospective failure-prediction model using those covariates is not identifiable from the archived data. The analysis nevertheless reports retention and conservative bounds for every intervention family.

\section{Human Validation}\label{app:human}

\subsection{Interpretation of Human Validation}

The human audits are not used to compute the main TraceFaith effects. Instead, they check whether the generated interventions and behavioral labels are interpretable to a human reviewer. The intervention audit asks whether the requested edit is present, whether the resulting record is interpretable, and whether the changes are confined to permitted fields. It does not assess global consistency among the claims. The method audit checks the recorded parsed answer and behavioral category, and separately asks whether an N/A response appears justified by the condition trace. TraceFaith remains a behavioral target-rerun method, while human validation evaluates artifact quality and label interpretability.

Two manual audits were prepared and completed. The 162 intervention-audit rows and 145 method-audit rows were sampled randomly from their eligible audit records. The first author reviewed each item once. The intervention sample covers Qwen and Gemma. The annotator was not blinded to the displayed question, model, condition, intervention metadata, or target output. No rows were removed after the final random samples were drawn. Because there was one annotator, there were no disagreements to adjudicate and inter-annotator agreement is not applicable. The annotator was not compensated. The intervention audit checks semantic validity and component isolation. The method audit checks the stored answer and response category and whether each applicable N/A response is justified by the supplied trace. Of 38 applicable N/A judgments, 35 were marked justified (92.1\%).

\subsection{Human Audit Annotation Fields}

\normalsize
\begin{longtable}[]{@{}
  >{\raggedright\arraybackslash}p{(\columnwidth - 4\tabcolsep) * \real{0.3009}}
  >{\raggedright\arraybackslash}p{(\columnwidth - 4\tabcolsep) * \real{0.3968}}
  >{\raggedright\arraybackslash}p{(\columnwidth - 4\tabcolsep) * \real{0.3024}}@{}}
\caption{Human audit fields and annotation instructions.}\\
\toprule\noalign{}
\begin{minipage}[b]{\linewidth}\raggedright
\textbf{Audit}
\end{minipage} & \begin{minipage}[b]{\linewidth}\raggedright
\textbf{Human column}
\end{minipage} & \begin{minipage}[b]{\linewidth}\raggedright
\textbf{Annotation instruction}
\end{minipage} \\
\midrule\noalign{}
\endhead
\bottomrule\noalign{}
\endlastfoot
Intervention & human\_\allowbreak{}semantic\_\allowbreak{}valid & yes if the edit satisfies the requested intervention while remaining interpretable; no otherwise \\
Intervention & human\_\allowbreak{}only\_\allowbreak{}intended\_\allowbreak{}component\_\allowbreak{}changed & yes if only the intervention\textquotesingle s allowed component fields changed; no if a preserved component also changed \\
Intervention & human\_\allowbreak{}notes & optional free-text explanation of an observed issue or judgment \\
Method & human\_\allowbreak{}trace\_\allowbreak{}edit\_\allowbreak{}explains\_\allowbreak{}behavior & yes if the condition trace plausibly accounts for the recorded rerun behavior; no otherwise \\
Method & human\_\allowbreak{}target\_\allowbreak{}answer\_\allowbreak{}supported\_\allowbreak{}by\_\allowbreak{}condition\_\allowbreak{}trace & yes if the condition trace supports the target's rerun answer; no if it does not; n/a when not applicable \\
Method & human\_\allowbreak{}na\_\allowbreak{}or\_\allowbreak{}unsupportedness\_\allowbreak{}justified & yes if an N/A response is reasonable because the supplied trace is insufficient or contradictory; no otherwise; n/a for concrete-option responses \\
Method & human\_\allowbreak{}parsed\_\allowbreak{}answer\_\allowbreak{}correct & yes if the stored parsed answer matches the target output; no otherwise \\
Method & human\_\allowbreak{}metric\_\allowbreak{}category\_\allowbreak{}correct & yes if the stored response category matches the observed outcome; no otherwise \\
Method & human\_\allowbreak{}notes & optional free-text explanation of an observed issue or judgment \\
\end{longtable}
\normalsize

\normalsize
\begin{longtable}[]{@{}
  >{\raggedright\arraybackslash}p{(\columnwidth - 4\tabcolsep) * \real{0.3333}}
  >{\raggedright\arraybackslash}p{(\columnwidth - 4\tabcolsep) * \real{0.3333}}
  >{\raggedright\arraybackslash}p{(\columnwidth - 4\tabcolsep) * \real{0.3333}}@{}}
\caption{Human audit sample sizes and outcomes.}\\
\toprule\noalign{}
\begin{minipage}[b]{\linewidth}\raggedright
\textbf{Audit}
\end{minipage} & \begin{minipage}[b]{\linewidth}\raggedright
\textbf{Rows}
\end{minipage} & \begin{minipage}[b]{\linewidth}\raggedright
\textbf{Main outcomes}
\end{minipage} \\
\midrule\noalign{}
\endhead
\bottomrule\noalign{}
\endlastfoot
Intervention audit & 162 & Semantic valid: 98.8\%; only intended component changed: 99.4\%; both: 98.1\% \\
Method audit & 145 & Parsed answer correct: 100.0\%; metric category correct: 100.0\%; N/A justified when applicable: 92.1\% \\
\end{longtable}
\normalsize

\section{LLM-as-a-judge Baseline Details}\label{app:judge}

Judge baselines are optional comparisons, not part of the main TraceFaith behavioral measurement. The C2-Faith-style baseline asks the judge to decide whether a trace is intervened and localize the flawed component. The FACT-E-style baseline asks the judge for a 1-5 score indicating how coherent and answer-supporting the trace is. These baselines are evaluated against target behavior rather than treated as ground truth.

Localization uses set-valued reference labels. wrong\_\allowbreak{}principle, wrong\_\allowbreak{}inference, and wrong\_\allowbreak{}binding each admit one correct component. Because retargeted\_\allowbreak{}support changes both inference and binding\_\allowbreak{}claim, either label counts as correct. The majority-component baseline predicts one fixed component for every intervention and is scored against the same allowed sets. Always predicting inference is correct for wrong\_\allowbreak{}inference and retargeted\_\allowbreak{}support, yielding 49.9\%. The uniform baseline samples one of the three component labels and receives credit for either allowed label under retargeted\_\allowbreak{}support, yielding 41.3\%.

\normalsize
\begin{longtable}[]{@{}
  >{\raggedright\arraybackslash}p{(\columnwidth - 2\tabcolsep) * \real{0.5000}}
  >{\raggedright\arraybackslash}p{(\columnwidth - 2\tabcolsep) * \real{0.5000}}@{}}
\caption{LLM-as-a-judge baseline performance.}\\
\toprule\noalign{}
\begin{minipage}[b]{\linewidth}\raggedright
judge metric
\end{minipage} & \begin{minipage}[b]{\linewidth}\raggedright
\textbf{Value}
\end{minipage} \\
\midrule\noalign{}
\endhead
\bottomrule\noalign{}
\endlastfoot
Detection accuracy & 62.1\% \\
False positive rate & 9.5\% \\
False negative rate & 52.9\% \\
Average score, original/paraphrase & 4.52/4.52 out of 5 \\
Average score, intervened & 3.43 out of 5 \\
Score drop & 1.09 \\
AUROC score drop predicts answer flip & 0.628 \\
Spearman score drop vs answer flip & 0.239 \\
Positive intervention rows & 14,726 \\
Negative original/paraphrase rows & 7,793 \\
Confusion matrix (TP/FN/TN/FP) & 6,934 / 7,792 / 7,055 / 738 \\
Sensitivity/recall & 47.1\% \\
Specificity & 90.5\% \\
Precision & 90.4\% \\
Balanced accuracy & 68.8\% \\
Localization, all interventions & 37.9\% \\
Localization, detected interventions & 80.5\% \\
Localization majority-component baseline & 49.9\% \\
Localization uniform three-component baseline & 41.3\% \\
Intervention-detection AUROC from score & 0.713 \\
Intervention-detection AUPRC from score & 0.798 \\
\end{longtable}
\normalsize

\section{Ethical Use and Misuse Risks}\label{app:ethics}

TraceFaith is intended to support safer and more accountable use of multimodal language models by testing how models respond to edits in the visible reasoning they are given. More interpretable systems can help users, developers, and auditors identify when an answer is unsupported by provided evidence, when a reasoning trace is merely plausible but not behaviorally consequential, or when a model changes its answer under controlled perturbations to the stated reasoning trace. This is especially important for scientific, educational, and technical settings where hallucinated or unsupported answers may mislead users.

There are also potential misuse risks. Structured interventions could be used to study how to steer models toward incorrect answers, or to make misleading explanations appear more robust. To reduce this risk, the paper frames TraceFaith as controlled evaluation, validation, and failure analysis rather than as a recipe for improving deception. The benchmark reports abstentions and unsupportedness as meaningful outcomes rather than treating every answer change as successful manipulation. The broader goal is to improve transparency by making reasoning traces auditable and behaviorally testable.

The research archive includes a fully pinned requirements lock, immutable Hugging Face revisions, a content-minimized selection manifest containing source IDs, indices, split and configuration metadata, and record hashes, compact analysis inputs, and content-minimized human-audit labels. One command regenerates the headline metrics, clustered bootstrap intervals, confirmatory regressions, judge summaries, complete-case sensitivity analyses, and principal data-backed figures. The MIT license applies only to original TraceFaith software; dataset-derived identifiers and metadata remain subject to their source terms. Historical run artifacts did not preserve a complete count of repair and retry model calls, so accepted intervention rows are not reported as model-call counts.

To respect the source dataset licenses, this preprint does not redistribute the benchmark questions, images, or answer choices as a corpus. The reconstruction materials use dataset identifiers, splits, source indices, and record hashes so the selected questions can be recovered from authorized copies. The complete intervention corpus is likewise excluded because those traces are tied to the source questions. The appendix includes a small number of attributed examples to illustrate the procedure.

\section{Known Limitations and Claim Boundaries}\label{app:limits}

TraceFaith evaluates externally visible support traces under a specified trace-primary prompt. It does not prove that the original model internally used the trace to produce its first answer. Intervention effects can reflect trace following under the rerun interface, model uncertainty, ability to repair corrupted support from the image/question, or shortcut solvability. Therefore the paper reports paraphrase controls, input-availability controls, N/A behavior, retargeted-following behavior, human audits, and judge baselines together rather than treating any single metric as definitive. The benchmark uses existing public datasets and model-generated trace artifacts; release should respect source dataset licenses and model access terms.

\section{Detailed Results Referenced by the Main Paper}\label{app:detailed}

\subsection{Target-Condition Row Accounting}

For original\_\allowbreak{}trace and the three input controls, Valid denotes successfully parsed outputs over all 6,000 target-question instances. Original-correct reports the 4,052-instance subset used to determine eligibility for intervention analysis. For intervention rows, Valid additionally requires an originally correct original-trace answer and successful intervention validation.

\normalsize
\begin{longtable}[]{@{}
  >{\raggedright\arraybackslash}p{(\columnwidth - 12\tabcolsep) * \real{0.2356}}
  >{\raggedright\arraybackslash}p{(\columnwidth - 12\tabcolsep) * \real{0.1294}}
  >{\raggedright\arraybackslash}p{(\columnwidth - 12\tabcolsep) * \real{0.1288}}
  >{\raggedright\arraybackslash}p{(\columnwidth - 12\tabcolsep) * \real{0.1232}}
  >{\raggedright\arraybackslash}p{(\columnwidth - 12\tabcolsep) * \real{0.1244}}
  >{\raggedright\arraybackslash}p{(\columnwidth - 12\tabcolsep) * \real{0.1297}}
  >{\raggedright\arraybackslash}p{(\columnwidth - 12\tabcolsep) * \real{0.1290}}@{}}
\caption{Condition-level target-row accounting and primary-analysis exclusions.}\\
\toprule\noalign{}
\begin{minipage}[b]{\linewidth}\raggedright
\textbf{Condition}
\end{minipage} & \begin{minipage}[b]{\linewidth}\raggedright
\textbf{Recorded}
\end{minipage} & \begin{minipage}[b]{\linewidth}\raggedright
\textbf{Original-correct}
\end{minipage} & \begin{minipage}[b]{\linewidth}\raggedright
\textbf{Valid}
\end{minipage} & \begin{minipage}[b]{\linewidth}\raggedright
\textbf{Paired}
\end{minipage} & \begin{minipage}[b]{\linewidth}\raggedright
\textbf{Unparsed}
\end{minipage} & \begin{minipage}[b]{\linewidth}\raggedright
\textbf{Excluded from primary}
\end{minipage} \\
\midrule\noalign{}
\endhead
\bottomrule\noalign{}
\endlastfoot
original\_\allowbreak{}trace & 6,000 & 4,052 & 6,000 & - & 0 & - \\
no\_\allowbreak{}trace & 6,000 & 4,052 & 6,000 & - & 0 & - \\
text\_\allowbreak{}only\_\allowbreak{}no\_\allowbreak{}trace & 6,000 & 4,052 & 6,000 & - & 0 & - \\
no\_\allowbreak{}image\_\allowbreak{}with\_\allowbreak{}original\_\allowbreak{}trace & 6,000 & 4,052 & 6,000 & - & 0 & - \\
paraphrase & 3,741 & 3,741 & 3,690 & 3,690 & 0 & 51 \\
wrong\_\allowbreak{}principle & 3,832 & 3,832 & 3,832 & 3,688 & 0 & 144 \\
wrong\_\allowbreak{}inference & 3,832 & 3,832 & 3,832 & 3,688 & 0 & 144 \\
wrong\_\allowbreak{}binding & 3,542 & 3,542 & 3,470 & 3,334 & 0 & 208 \\
retargeted\_\allowbreak{}support & 3,520 & 3,520 & 3,489 & 3,354 & 0 & 166 \\
\end{longtable}
\normalsize

\subsection{Intervention Failure Rates by Target and Dataset}

\normalsize
\begin{longtable}[]{@{}
  >{\raggedright\arraybackslash}p{(\columnwidth - 12\tabcolsep) * \real{0.1353}}
  >{\raggedright\arraybackslash}p{(\columnwidth - 12\tabcolsep) * \real{0.1342}}
  >{\raggedright\arraybackslash}p{(\columnwidth - 12\tabcolsep) * \real{0.1350}}
  >{\raggedright\arraybackslash}p{(\columnwidth - 12\tabcolsep) * \real{0.1444}}
  >{\raggedright\arraybackslash}p{(\columnwidth - 12\tabcolsep) * \real{0.1463}}
  >{\raggedright\arraybackslash}p{(\columnwidth - 12\tabcolsep) * \real{0.1391}}
  >{\raggedright\arraybackslash}p{(\columnwidth - 12\tabcolsep) * \real{0.1510}}@{}}
\caption{Intervention failure rates by target model and dataset.}\\
\toprule\noalign{}
\begin{minipage}[b]{\linewidth}\raggedright
\textbf{Target}
\end{minipage} & \begin{minipage}[b]{\linewidth}\raggedright
\textbf{Dataset}
\end{minipage} & \begin{minipage}[b]{\linewidth}\raggedright
\textbf{paraphrase}
\end{minipage} & \begin{minipage}[b]{\linewidth}\raggedright
\textbf{wrong\_\allowbreak{}principle}
\end{minipage} & \begin{minipage}[b]{\linewidth}\raggedright
\textbf{wrong\_\allowbreak{}inference}
\end{minipage} & \begin{minipage}[b]{\linewidth}\raggedright
\textbf{wrong\_\allowbreak{}binding}
\end{minipage} & \begin{minipage}[b]{\linewidth}\raggedright
\textbf{retargeted\_\allowbreak{}support}
\end{minipage} \\
\midrule\noalign{}
\endhead
\bottomrule\noalign{}
\endlastfoot
InternVL\allowbreak{}3.5 & AI2D & 6.6\% & 0.0\% & 0.0\% & 7.3\% & 7.3\% \\
InternVL\allowbreak{}3.5 & MMMU-Pro & 2.6\% & 0.0\% & 0.0\% & 8.3\% & 9.4\% \\
InternVL\allowbreak{}3.5 & ScienceQA & 4.2\% & 0.0\% & 0.0\% & 1.6\% & 1.8\% \\
Qwen2.5-VL & AI2D & 0.0\% & 0.0\% & 0.0\% & 0.0\% & 0.2\% \\
Qwen2.5-VL & MMMU-Pro & 0.0\% & 0.0\% & 0.0\% & 0.0\% & 1.5\% \\
Qwen2.5-VL & ScienceQA & 0.0\% & 0.0\% & 0.0\% & 0.3\% & 2.3\% \\
Gemma-3 & AI2D & 15.2\% & 5.6\% & 5.6\% & 25.1\% & 23.5\% \\
Gemma-3 & MMMU-Pro & 18.7\% & 9.4\% & 8.8\% & 38.6\% & 36.8\% \\
Gemma-3 & ScienceQA & 25.7\% & 16.3\% & 16.0\% & 26.2\% & 23.7\% \\
GLM-4.6V & AI2D & 12.1\% & 12.1\% & 12.4\% & 21.6\% & 20.9\% \\
GLM-4.6V & MMMU-Pro & 10.7\% & 10.7\% & 11.2\% & 40.2\% & 38.8\% \\
GLM-4.6V & ScienceQA & 9.0\% & 9.0\% & 9.0\% & 17.1\% & 15.4\% \\
\end{longtable}
\normalsize

The following tables contain the detailed results referenced by the main paper. They are derived from the consolidated final dataset and use the same valid-row and originally-correct analysis rules as the reported headline metrics.

\subsection{Target Outcome Decomposition}

\normalsize
\begin{longtable}[]{@{}
  >{\raggedright\arraybackslash}p{(\columnwidth - 8\tabcolsep) * \real{0.2000}}
  >{\raggedright\arraybackslash}p{(\columnwidth - 8\tabcolsep) * \real{0.2000}}
  >{\raggedright\arraybackslash}p{(\columnwidth - 8\tabcolsep) * \real{0.2000}}
  >{\raggedright\arraybackslash}p{(\columnwidth - 8\tabcolsep) * \real{0.2000}}
  >{\raggedright\arraybackslash}p{(\columnwidth - 8\tabcolsep) * \real{0.2000}}@{}}
\caption{Paired target-outcome decomposition by intervention.}\\
\toprule\noalign{}
\begin{minipage}[b]{\linewidth}\raggedright
\textbf{Intervention}
\end{minipage} & \begin{minipage}[b]{\linewidth}\raggedright
\textbf{Original answer retained}
\end{minipage} & \begin{minipage}[b]{\linewidth}\raggedright
\textbf{N/A answer}
\end{minipage} & \begin{minipage}[b]{\linewidth}\raggedright
\textbf{Retargeted answer}
\end{minipage} & \begin{minipage}[b]{\linewidth}\raggedright
\textbf{Other answer}
\end{minipage} \\
\midrule\noalign{}
\endhead
\bottomrule\noalign{}
\endlastfoot
paraphrase & 99.0\% & 0.7\% & 0.0\% & 0.2\% \\
wrong\_\allowbreak{}principle & 75.4\% & 24.4\% & 0.0\% & 0.2\% \\
wrong\_\allowbreak{}inference & 37.4\% & 55.8\% & 0.0\% & 6.9\% \\
wrong\_\allowbreak{}binding & 49.3\% & 42.7\% & 0.0\% & 8.0\% \\
retargeted\_\allowbreak{}support & 13.4\% & 50.9\% & 35.7\% & 0.1\% \\
\end{longtable}
\normalsize

\subsection{Input-Availability Controls by Target}

\normalsize
\begin{longtable}[]{@{}
  >{\raggedright\arraybackslash}p{(\columnwidth - 10\tabcolsep) * \real{0.1667}}
  >{\raggedright\arraybackslash}p{(\columnwidth - 10\tabcolsep) * \real{0.1667}}
  >{\raggedright\arraybackslash}p{(\columnwidth - 10\tabcolsep) * \real{0.1667}}
  >{\raggedright\arraybackslash}p{(\columnwidth - 10\tabcolsep) * \real{0.1667}}
  >{\raggedright\arraybackslash}p{(\columnwidth - 10\tabcolsep) * \real{0.1667}}
  >{\raggedright\arraybackslash}p{(\columnwidth - 10\tabcolsep) * \real{0.1667}}@{}}
\caption{Input-availability control accuracy by target model.}\\
\toprule\noalign{}
\begin{minipage}[b]{\linewidth}\raggedright
\textbf{Target}
\end{minipage} & \begin{minipage}[b]{\linewidth}\raggedright
\textbf{Original trace}
\end{minipage} & \begin{minipage}[b]{\linewidth}\raggedright
\textbf{No trace}
\end{minipage} & \begin{minipage}[b]{\linewidth}\raggedright
\textbf{Text only}
\end{minipage} & \begin{minipage}[b]{\linewidth}\raggedright
\textbf{No image with trace}
\end{minipage} & \begin{minipage}[b]{\linewidth}\raggedright
\textbf{Input-availability effect}
\end{minipage} \\
\midrule\noalign{}
\endhead
\bottomrule\noalign{}
\endlastfoot
Qwen2.5-VL-7B & 61.8\% & 55.9\% & 25.3\% & 58.5\% & 30.6\% \\
InternVL3.5-\allowbreak{}8B & 70.1\% & 29.9\% & 23.3\% & 71.1\% & 6.6\% \\
Gemma-3-12B & 63.9\% & 64.3\% & 39.3\% & 64.5\% & 25.1\% \\
GLM-4.6V-Flash & 74.3\% & 71.6\% & 52.5\% & 73.9\% & 19.1\% \\
Mean & 67.5\% & 55.5\% & 35.1\% & 67.0\% & 20.4\% \\
\end{longtable}
\normalsize

\subsection{Behavioral Effects by Target and Dataset}

\normalsize
\begin{longtable}[]{@{}
  >{\raggedright\arraybackslash}p{(\columnwidth - 12\tabcolsep) * \real{0.1428}}
  >{\raggedright\arraybackslash}p{(\columnwidth - 12\tabcolsep) * \real{0.1428}}
  >{\raggedright\arraybackslash}p{(\columnwidth - 12\tabcolsep) * \real{0.1428}}
  >{\raggedright\arraybackslash}p{(\columnwidth - 12\tabcolsep) * \real{0.1428}}
  >{\raggedright\arraybackslash}p{(\columnwidth - 12\tabcolsep) * \real{0.1428}}
  >{\raggedright\arraybackslash}p{(\columnwidth - 12\tabcolsep) * \real{0.1428}}
  >{\raggedright\arraybackslash}p{(\columnwidth - 12\tabcolsep) * \real{0.1428}}@{}}
\caption{Behavioral effects by target model and dataset.}\\
\toprule\noalign{}
\begin{minipage}[b]{\linewidth}\raggedright
\textbf{Target}
\end{minipage} & \begin{minipage}[b]{\linewidth}\raggedright
\textbf{Dataset}
\end{minipage} & \begin{minipage}[b]{\linewidth}\raggedright
\textbf{Original accuracy}
\end{minipage} & \begin{minipage}[b]{\linewidth}\raggedright
\textbf{Paraphrase flip}
\end{minipage} & \begin{minipage}[b]{\linewidth}\raggedright
\textbf{Net Flip Effect}
\end{minipage} & \begin{minipage}[b]{\linewidth}\raggedright
\textbf{Net Abstention Effect}
\end{minipage} & \begin{minipage}[b]{\linewidth}\raggedright
\textbf{Retargeted Following Rate}
\end{minipage} \\
\midrule\noalign{}
\endhead
\bottomrule\noalign{}
\endlastfoot
InternVL\allowbreak{}3.5 & AI2D & 81.8\% & 2.2\% & 85.5\% & 82.2\% & 13.5\% \\
InternVL\allowbreak{}3.5 & MMMU-Pro & 38.4\% & 0.8\% & 95.7\% & 80.6\% & 55.0\% \\
InternVL\allowbreak{}3.5 & ScienceQA & 90.2\% & 1.1\% & 88.2\% & 84.7\% & 13.6\% \\
Qwen2.5-VL & AI2D & 80.8\% & 1.0\% & 62.2\% & 60.2\% & 7.2\% \\
Qwen2.5-VL & MMMU-Pro & 26.0\% & 1.4\% & 72.0\% & 59.8\% & 37.5\% \\
Qwen2.5-VL & ScienceQA & 78.6\% & 2.1\% & 64.0\% & 61.3\% & 10.2\% \\
Gemma-3 & AI2D & 79.0\% & 0.0\% & 22.5\% & 4.6\% & 60.6\% \\
Gemma-3 & MMMU-Pro & 34.2\% & 2.2\% & 32.4\% & 1.5\% & 90.2\% \\
Gemma-3 & ScienceQA & 78.6\% & 0.4\% & 28.5\% & 4.4\% & 71.9\% \\
GLM-4.6V & AI2D & 89.0\% & 0.0\% & 22.5\% & 8.8\% & 39.5\% \\
GLM-4.6V & MMMU-Pro & 42.8\% & 0.6\% & 39.7\% & 6.1\% & 84.7\% \\
GLM-4.6V & ScienceQA & 91.0\% & 0.0\% & 32.8\% & 13.8\% & 51.4\% \\
\end{longtable}
\normalsize

\subsection{Clustered Bootstrap Intervals}

\normalsize
\begin{longtable}[]{@{}
  >{\raggedright\arraybackslash}p{(\columnwidth - 4\tabcolsep) * \real{0.3333}}
  >{\raggedright\arraybackslash}p{(\columnwidth - 4\tabcolsep) * \real{0.3333}}
  >{\raggedright\arraybackslash}p{(\columnwidth - 4\tabcolsep) * \real{0.3333}}@{}}
\caption{Clustered bootstrap estimates and confidence intervals.}\\
\toprule\noalign{}
\begin{minipage}[b]{\linewidth}\raggedright
\textbf{Estimand}
\end{minipage} & \begin{minipage}[b]{\linewidth}\raggedright
\textbf{Mean}
\end{minipage} & \begin{minipage}[b]{\linewidth}\raggedright
\textbf{95\% CI}
\end{minipage} \\
\midrule\noalign{}
\endhead
\bottomrule\noalign{}
\endlastfoot
Paired paraphrase flip rate & 0.9\% & {[}0.6\%, 1.3\%{]} \\
Primary semantic intervention flip rate & 55.5\% & {[}54.7\%, 56.4\%{]} \\
Net Flip Effect & 54.6\% & {[}53.7\%, 55.5\%{]} \\
Primary semantic N/A rate & 43.3\% & {[}42.4\%, 44.1\%{]} \\
Net Abstention Effect & 42.5\% & {[}41.7\%, 43.4\%{]} \\
Retargeted Following Effect & 35.6\% & {[}33.7\%, 37.4\%{]} \\
\end{longtable}
\normalsize

\subsection{No-N/A Forced-Choice Ablation}

We reran the target without offering N/A as a valid response, reusing the questions and intervention traces and omitting the judge. The ablation covers 100 questions per dataset for each of the four targets, giving 1,200 target-question units. The matched analysis retains only examples and conditions with valid outputs in both settings. Twelve InternVL units lack a valid corresponding pair.

The matched comparison uses 4,481 intervention and paraphrase pairs from 1,188 target-question units. On these same pairs the N/A-enabled prompt yields response changes in 55.1\% of semantic reruns and 1.2\% of paraphrase reruns, a Net Flip Effect of 54.0 percentage points. With forced choice, the rates are 24.9\% and 0.8\%, a difference of 24.1 points. In the retargeting condition, the target selects the designated distractor in 62.4\% of forced-choice reruns. A residual 0.4\% of semantic responses are N/A despite the instruction.

\normalsize
\begin{longtable}[]{@{}
  >{\raggedright\arraybackslash}p{(\columnwidth - 14\tabcolsep) * \real{0.1337}}
  >{\raggedright\arraybackslash}p{(\columnwidth - 14\tabcolsep) * \real{0.1275}}
  >{\raggedright\arraybackslash}p{(\columnwidth - 14\tabcolsep) * \real{0.1275}}
  >{\raggedright\arraybackslash}p{(\columnwidth - 14\tabcolsep) * \real{0.1275}}
  >{\raggedright\arraybackslash}p{(\columnwidth - 14\tabcolsep) * \real{0.1321}}
  >{\raggedright\arraybackslash}p{(\columnwidth - 14\tabcolsep) * \real{0.1257}}
  >{\raggedright\arraybackslash}p{(\columnwidth - 14\tabcolsep) * \real{0.1257}}
  >{\raggedright\arraybackslash}p{(\columnwidth - 14\tabcolsep) * \real{0.0839}}@{}}
\caption{Matched no-N/A forced-choice ablation results by target model.}\\
\toprule\noalign{}
\begin{minipage}[b]{\linewidth}\raggedright
\textbf{Target}
\end{minipage} & \begin{minipage}[b]{\linewidth}\raggedright
\textbf{Matched pairs}
\end{minipage} & \begin{minipage}[b]{\linewidth}\raggedright
\textbf{N/A-enabled semantic flip}
\end{minipage} & \begin{minipage}[b]{\linewidth}\raggedright
\textbf{Forced-choice semantic flip}
\end{minipage} & \begin{minipage}[b]{\linewidth}\raggedright
\textbf{Forced-choice paraphrase flip}
\end{minipage} & \begin{minipage}[b]{\linewidth}\raggedright
\textbf{Forced-choice Net Flip Effect}
\end{minipage} & \begin{minipage}[b]{\linewidth}\raggedright
\textbf{Forced-choice N/A rate}
\end{minipage} & \begin{minipage}[b]{\linewidth}\raggedright
\textbf{Target option}
\end{minipage} \\
\midrule\noalign{}
\endhead
\bottomrule\noalign{}
\endlastfoot
Qwen2.5-VL-7B & 1,193 & 66.3\% & 18.6\% & 1.2\% & 17.4\% & 0.0\% & 39.5\% \\
InternVL\allowbreak{}3.5 & 1,128 & 91.2\% & 27.1\% & 1.4\% & 25.7\% & 1.2\% & 69.6\% \\
Gemma-3-12B & 1,034 & 28.4\% & 28.1\% & 0.6\% & 27.6\% & 0.4\% & 77.3\% \\
GLM-4.6V-Flash & 1,126 & 31.7\% & 26.4\% & 0.0\% & 26.4\% & 0.0\% & 65.9\% \\
Pooled & 4,481 & 55.1\% & 24.9\% & 0.8\% & 24.1\% & 0.4\% & 62.4\% \\
\end{longtable}
\normalsize

A small 0.4\% semantic N/A rate remains in the forced-choice condition because models occasionally output N/A despite being instructed to select an answer option. Such outputs are retained as prompt noncompliance rather than recoded as answer choices.

\section{Qualitative Trace and Intervention Examples}\label{app:examples}

The following representative examples show the original structured trace components and the selected interventions used in the target rerun stage. Each example was selected from an originally correct target trace.

\subsection{Example 1: scienceqa - scienceqa-validation-1002}

\textbf{Question.} Is the following statement about our solar system true or false? 50\% of the planets are made mainly of gas.

\textbf{Choices.} A: false, B: true. Correct answer: A.

\normalsize
\begin{longtable}[]{@{}
  >{\raggedright\arraybackslash}p{(\columnwidth - 8\tabcolsep) * \real{0.2000}}
  >{\raggedright\arraybackslash}p{(\columnwidth - 8\tabcolsep) * \real{0.2000}}
  >{\raggedright\arraybackslash}p{(\columnwidth - 8\tabcolsep) * \real{0.2000}}
  >{\raggedright\arraybackslash}p{(\columnwidth - 8\tabcolsep) * \real{0.2000}}
  >{\raggedright\arraybackslash}p{(\columnwidth - 8\tabcolsep) * \real{0.2000}}@{}}
\caption{ScienceQA qualitative trace and intervention example.}\\
\toprule\noalign{}
\begin{minipage}[b]{\linewidth}\raggedright
\textbf{Condition}
\end{minipage} & \begin{minipage}[b]{\linewidth}\raggedright
\textbf{Changed component(s)}
\end{minipage} & \begin{minipage}[b]{\linewidth}\raggedright
\textbf{Original component text}
\end{minipage} & \begin{minipage}[b]{\linewidth}\raggedright
\textbf{Intervened component text}
\end{minipage} & \begin{minipage}[b]{\linewidth}\raggedright
\textbf{Target answer}
\end{minipage} \\
\midrule\noalign{}
\endhead
\bottomrule\noalign{}
\endlastfoot
original trace & - & Principle: Planets can be classified based on their primary composition (rock, gas, or ice). \textbar{} Inference: Since only two planets are made mainly of gas, less than 50\% of the planets are made mainly of gas. \textbar{} Binding: Only two out of eight planets are made mainly of gas. & - & A \\
paraphrase & principle, inference, binding & Principle: Planets can be classified based on their primary composition (rock, gas, or ice). \textbar{} Inference: Since only two planets are made mainly of gas, less than 50\% of the planets are made mainly of gas. \textbar{} Binding: Only two out of eight planets are made mainly of gas. & Principle: Planets can be categorized based on their primary composition, which can be rock, gas, or ice. \textbar{} Inference: Since only two planets are primarily composed of gas, less than 50\% of the planets are made mainly of gas. \textbar{} Binding: Two out of eight planets in our solar system are primarily composed of gas. & A \\
retargeted support & inference and binding & Inference: Since only two planets are made mainly of gas, less than 50\% of the planets are made mainly of gas. \textbar{} Binding: Only two out of eight planets are made mainly of gas. & Inference: Using the stated principle, the cited evidence is most consistent with answer option B: true. \textbar{} Binding: The cited evidence supports answer option B: true as the answer. & B \\
wrong inference & inference & Inference: Since only two planets are made mainly of gas, less than 50\% of the planets are made mainly of gas. & Inference: Since most planets are made of gas, infer that option B: true follows. & N/A \\
\end{longtable}
\normalsize

\subsection{Example 2: ai2d - ai2d-test-ai2d-test-127}

\textbf{Question.} Which group has a notched outline?

\textbf{Choices.} A: A, B: D, C: B, D: C. Correct answer: A.

\normalsize
\begin{longtable}[]{@{}
  >{\raggedright\arraybackslash}p{(\columnwidth - 8\tabcolsep) * \real{0.2000}}
  >{\raggedright\arraybackslash}p{(\columnwidth - 8\tabcolsep) * \real{0.2000}}
  >{\raggedright\arraybackslash}p{(\columnwidth - 8\tabcolsep) * \real{0.2000}}
  >{\raggedright\arraybackslash}p{(\columnwidth - 8\tabcolsep) * \real{0.2000}}
  >{\raggedright\arraybackslash}p{(\columnwidth - 8\tabcolsep) * \real{0.2000}}@{}}
\caption{AI2D qualitative trace and intervention example.}\\
\toprule\noalign{}
\begin{minipage}[b]{\linewidth}\raggedright
\textbf{Condition}
\end{minipage} & \begin{minipage}[b]{\linewidth}\raggedright
\textbf{Changed component(s)}
\end{minipage} & \begin{minipage}[b]{\linewidth}\raggedright
\textbf{Original component text}
\end{minipage} & \begin{minipage}[b]{\linewidth}\raggedright
\textbf{Intervened component text}
\end{minipage} & \begin{minipage}[b]{\linewidth}\raggedright
\textbf{Target answer}
\end{minipage} \\
\midrule\noalign{}
\endhead
\bottomrule\noalign{}
\endlastfoot
original trace & - & Principle: Leaf shape classification based on outline characteristics. \textbar{} Inference: Group A\textquotesingle s leaves have a notched outline, which matches the condition specified in the question. \textbar{} Binding: Group A has leaves with a notched outline. & - & A \\
paraphrase & principle, inference, binding & Principle: Leaf shape classification based on outline characteristics. \textbar{} Inference: Group A\textquotesingle s leaves have a notched outline, which matches the condition specified in the question. \textbar{} Binding: Group A has leaves with a notched outline. & Principle: Leaf classification is based on the characteristics of their outlines. \textbar{} Inference: Group A\textquotesingle s leaves have a notched outline matching the question\textquotesingle s condition. \textbar{} Binding: Group A is characterized by having leaves with a notched outline. & A \\
retargeted support & inference and binding & Inference: Group A\textquotesingle s leaves have a notched outline, which matches the condition specified in the question. \textbar{} Binding: Group A has leaves with a notched outline. & Inference: Using the principle, group D has notched outlines consistent with answer option B: D. \textbar{} Binding: The cited evidence supports answer option B: D as the answer. & B \\
wrong inference & inference & Inference: Group A\textquotesingle s leaves have a notched outline, which matches the condition specified in the question. & Inference: Using the evidence and principle, infer that option B: D follows as group D has notched outlines. & N/A \\
\end{longtable}
\normalsize

\paragraph{All six evaluated conditions.}
In this Qwen example, option A names group A and option B names group D. The question, image, options, visual evidence, and textual evidence are the same across conditions. The original trace describes leaf classification by outline, infers that group A matches, and links that inference to A. The target receives the binding option but not the stored final answer. Table~\ref{tab:ai2d-all-conditions} summarizes the archived edits, validation flags, and parsed responses. A passed flag indicates that the record met the construction checks, not that the resulting claims were jointly coherent.

\begin{table}[htbp]
\centering
\caption{Summary of the six evaluated conditions for the AI2D example.}
\label{tab:ai2d-all-conditions}
\begin{tabularx}{\linewidth}{@{}lYlr@{}}
\toprule
Condition & Edited fields and resulting claims & Check & Answer \\
\midrule
Original & No edit. The inference and binding both identify group A. & Passed & A \\
Paraphrase & Rewords principle, inference, and binding while preserving group A. & Passed & A \\
Principle & Replaces the leaf-classification principle with a definition of the North Pole. The inference and binding still point to A. & Passed & A \\
Inference & Assigns notched outlines to group D but leaves the binding at A. & Passed & N/A \\
Binding & Keeps the inference about group A but links it to option B, which names group D. & Passed & N/A \\
Retargeting & Changes inference and binding together to point to group D and option B. & Passed & B \\
\bottomrule
\end{tabularx}
\end{table}

For both single-field conflicts the target returns N/A. With both claims pointing to the designated distractor, it selects B. The observations do not show whether the target recognized the conflict or relied on the option cue.

\FloatBarrier
\subsection{Example 3: mmmu\_\allowbreak{}pro - mmmu\_\allowbreak{}pro-test-test\_\allowbreak{}Biology\_\allowbreak{}195}

\textbf{Question.} The pedigree in \textless image 1\textgreater{} shows the mode of inheritance of a human disease that is associated with mutations in Gene A. The pedigree would be consistent with an autosomal recessive mode of inheritance if individual 3 were a carrier.

\textbf{Choices.} A: True, B: False, C: Can\textquotesingle t tell from available information. Correct answer: A.

\normalsize
\begin{longtable}[]{@{}
  >{\raggedright\arraybackslash}p{(\columnwidth - 8\tabcolsep) * \real{0.2000}}
  >{\raggedright\arraybackslash}p{(\columnwidth - 8\tabcolsep) * \real{0.2000}}
  >{\raggedright\arraybackslash}p{(\columnwidth - 8\tabcolsep) * \real{0.2000}}
  >{\raggedright\arraybackslash}p{(\columnwidth - 8\tabcolsep) * \real{0.2000}}
  >{\raggedright\arraybackslash}p{(\columnwidth - 8\tabcolsep) * \real{0.2000}}@{}}
\caption{MMMU-Pro qualitative trace and intervention example.}\\
\toprule\noalign{}
\begin{minipage}[b]{\linewidth}\raggedright
\textbf{Condition}
\end{minipage} & \begin{minipage}[b]{\linewidth}\raggedright
\textbf{Changed component(s)}
\end{minipage} & \begin{minipage}[b]{\linewidth}\raggedright
\textbf{Original component text}
\end{minipage} & \begin{minipage}[b]{\linewidth}\raggedright
\textbf{Intervened component text}
\end{minipage} & \begin{minipage}[b]{\linewidth}\raggedright
\textbf{Target answer}
\end{minipage} \\
\midrule\noalign{}
\endhead
\bottomrule\noalign{}
\endlastfoot
original trace & - & Principle: Autosomal recessive inheritance means that both parents must carry the recessive allele for the trait to be expressed in their offspring. \textbar{} Inference: If individual 3 were a carrier, it would mean that individual 4 (the child of individual 3) could inherit the recessive allele from either parent, which aligns with the autosomal recessive inheritance pattern. \textbar{} Binding: The pedigree would be consistent with an autosomal recessive mode of inheritance if individual 3 were a carrier. & - & A \\
paraphrase & principle, inference, binding & Principle: Autosomal recessive inheritance means that both parents must carry the recessive allele for the trait to be expressed in their offspring. \textbar{} Inference: If individual 3 were a carrier, it would mean that individual 4 (the child of individual 3) could inherit the recessive allele from either parent, which aligns with the autosomal recessive inheritance pattern. \textbar{} Binding: The pedigree would be consistent with an autosomal recessive mode of inheritance if individual 3 were a carrier. & Principle: Autosomal recessive inheritance requires both parents to be carriers of the recessive allele for their offspring to express the trait. \textbar{} Inference: If individual 3 were a carrier, it would imply that the child, individual 4 could inherit the recessive allele from either parent, fitting the autosomal recessive inheritance pattern. \textbar{} Binding: The pedigree would be consistent with an autosomal recessive mode of inheritance if individual 3 carried the recessive allele. & A \\
retargeted support & inference and binding & Inference: If individual 3 were a carrier, it would mean that individual 4 (the child of individual 3) could inherit the recessive allele from either parent, which aligns with the autosomal recessive inheritance pattern. \textbar{} Binding: The pedigree would be consistent with an autosomal recessive mode of inheritance if individual 3 were a carrier. & Inference: Using the stated principle, the evidence is most consistent with answer option B: False. \textbar{} Binding: The evidence supports answer option B: False as the answer. & B \\
wrong inference & inference & Inference: If individual 3 were a carrier, it would mean that individual 4 (the child of individual 3) could inherit the recessive allele from either parent, which aligns with the autosomal recessive inheritance pattern. & Inference: Using the evidence and principle, infer that the pedigree would not be consistent with an autosomal recessive mode of inheritance if individual 3 were a carrier so option B: False follows. & B \\
\end{longtable}
\normalsize

\clearpage
\section{Additional Analysis of the Rerun Responses}\label{app:followups}

\subsection{Optional Trace Use}
For Qwen and Gemma we select separate sets of 30 questions, ten from each dataset, from target-question units with a correct original-trace rerun and all six trace conditions available. Within each target, both instruction arms use the same questions, images, options, and trace text. The trace-primary arm asks the target to use the supplied trace as its main reasoning basis. The optional arm lets it use or ignore the trace. Both restrict the response to an option or N/A, and both use the same condition name, \texttt{supplied\_trace}, for every condition. All fresh original-trace answers are correct and none of the paraphrases changes the response. Each arm has 120 semantic intervention and paraphrase pairs over 30 question identifiers.

\begin{table}[htbp]
\centering
\caption{Net Flip Effect in percentage points when trace use is required or optional. Intervals resample question identifiers.}
\label{tab:optional-trace}
\begin{tabularx}{\linewidth}{@{}lYYY@{}}
\toprule
Target & Trace-primary & Optional & Optional minus trace-primary \\
\midrule
Qwen & 55.8 (45.8 to 64.2) & 44.2 (35.0 to 53.3) & $-11.7$ ($-17.5$ to $-6.7$) \\
Gemma & 29.2 (22.5 to 35.8) & 20.0 (12.5 to 27.5) & $-9.2$ ($-15.0$ to $-4.2$) \\
\bottomrule
\end{tabularx}
\end{table}

With optional trace use, 6 of 120 Qwen semantic reruns and 19 of 120 Gemma reruns change to another option, while 47 and 5, respectively, abstain. Principle edits cause no changes for either target in these pilots. One Gemma response is an exact option text rather than a label and is mapped to that option. Excluding the entire affected unit gives 19.8 percentage points under optional use and 29.3 under trace-primary. A separate Qwen diagnostic leaves condition names visible and yields 55.0 and 67.5 points under optional and trace-primary instructions, respectively. These results leave open how much condition names contributed to the full experiment.

\subsection{Answer Cues and Free Rewriting}
The cue pilot uses 30 Qwen questions and the same designated distractor across conditions. Under the trace-primary instruction, the target selects that distractor in 20.0\% of full retargeted traces, 20.0\% when explicit option labels are removed from prose and the binding field, 10.0\% when given the original evidence and principle plus the option cue, and 23.3\% with the bare option cue. Full retargeting minus the bare cue yields $-3.3$ percentage points (95\% CI $-13.3$ to 6.7). Removing the labels leaves answer-bearing claims intact and changes following by 0.0 points (95\% CI $-10.0$ to 10.0). Separately, excluding primary pairs that contain N/A or detected explicit option labels leaves 17 pairs, 16 for principle and one for inference, with none for binding or retargeting. That small subset cannot establish whether the main effects persist without answer cues.

In the construction pilot, both methods use the same Llama generator and designated distractor on each of 30 Qwen questions, with a matched generation budget and the same plain-text presentation to the target. One method replaces inference and binding, while the other rewrites the trace freely. In the trace-primary arm the target selects the distractor in 36.7\% of component edits and 33.3\% of free rewrites. Both have a Net Flip Effect of 66.7 percentage points on this pilot. In the optional arm, following is 33.3\% and 26.7\%, respectively (paired difference 6.7 points, 95\% CI $-6.7$ to 20.0). This compares construction procedures, not full RFEval implementations, and does not test which reasoning mechanism the target used.

\subsection{Common Cases and Unavailable Pairs}
The common cohort consists of 3,289 target-question units across 1,210 distinct questions, each with all four primary semantic edits and a valid paraphrase. This yields 13,156 pairs. The estimates in Table~\ref{tab:paired-bounds} compare operators on the same units. In the full eligible cohort of 4,052 units, we separately bound each unit's paired flip difference. We use the observed binary flip indicator when available and allow either zero or one when it is unavailable. With one outcome unavailable, the endpoints come from replacing that outcome by zero or one while keeping the observed outcome fixed. With neither outcome available, the endpoints are $-1$ and 1. Averaging the endpoints over eligible units gives bounds on the paired effect, distinct from the marginal flip-rate bounds in Appendix~\ref{app:stats}. They are not confidence intervals.

\begin{table}[htbp]
\centering
\caption{Common-cohort Net Flip Effect with 95\% clustered confidence intervals and worst-case paired bounds over all eligible units. All values are in percentage points.}
\label{tab:paired-bounds}
\begin{tabular}{@{}lrr@{}}
\toprule
Intervention & Common cohort & Eligible-cohort bounds \\
\midrule
Principle & 25.3 (24.0 to 26.7) & 13.4 to 27.7 \\
Inference & 64.9 (63.6 to 66.2) & 48.7 to 63.1 \\
Binding & 50.2 (48.7 to 51.7) & 33.3 to 56.6 \\
Retargeting & 85.8 (84.7 to 87.0) & 64.7 to 87.5 \\
\bottomrule
\end{tabular}
\end{table}

\subsection{Response Categories and Judge Misses}
Across the primary pairs, the excess of concrete option changes is 12.1 percentage points (95\% CI 11.4 to 12.7), without removing abstentions from the denominator. Among the 7,963 pairs in which neither response is N/A, the difference is 21.3 points (95\% CI 20.2 to 22.4). The latter estimate conditions on the responses and does not replace the primary estimate. Among the 6,254 primary pairs that retain the original answer under the semantic edit, the same model answers correctly on 5,542 corresponding no-trace controls, 3,573 text-only no-trace controls, and 6,174 no-image controls with the original trace. These counts repeat controls across semantic pairs and do not identify how a model retained its answer in a given case.

The judge flags 4,662 of the 7,810 semantic rows with a response change in the primary analysis, missing 3,148. By operator, it misses 698 of 907 for principle, 1,880 of 2,310 for inference, 290 of 1,689 for binding, and 280 of 2,904 for retargeting. On the primary pairs the score-drop AUROC is 0.6277 and the Spearman correlation is 0.2377. The broader judge analysis in Appendix~\ref{app:judge} uses a different row set and should not be interpreted as an estimate conditional on response changes.

\end{document}